\documentclass[11pt,letterpaper]{article}

\usepackage[letterpaper,margin=1in]{geometry}
\usepackage[T1]{fontenc}
\usepackage[utf8]{inputenc}
\usepackage{lmodern}
\usepackage{microtype}
\usepackage{amsmath,amssymb,mathtools}
\usepackage{graphicx}
\usepackage{adjustbox}
\usepackage{booktabs}
\usepackage{threeparttable}
\usepackage{tabularx}
\usepackage{array}
\usepackage{longtable}
\usepackage{caption}
\usepackage{enumitem}
\usepackage{placeins}
\usepackage{xcolor}
\usepackage[numbers,sort&compress]{natbib}
\usepackage[hidelinks]{hyperref}

\renewcommand{\arraystretch}{1.12}
\setlist{nosep,leftmargin=*}
\newcommand{\includegraphicsorplaceholder}[3][]{%
  \IfFileExists{#2}{%
    \includegraphics[#1]{#2}%
  }{%
    \PackageWarning{manuscript}{Missing figure file: #2}%
    \fbox{\begin{minipage}[c][#3][c]{0.92\linewidth}%
      \centering\textbf{Figure file not supplied}\\[0.5em]
      \texttt{\detokenize{#2}}\\[0.5em]
      Replace this placeholder with the original figure asset.
    \end{minipage}}%
  }%
}

\title{Credit-Risk Screening Under Fixed Review Capacity: An Uncertainty-Aware Comparison of Random Forest and Logistic Regression}
\author{Somyaranjan Rout$^{1}$ \qquad Md. Haidar Sharif$^{1,2,*}$\\[0.5em]\parbox{0.95\textwidth}{\centering\small $^{1}$ School of Computer and Information Sciences, University of the Cumberlands,  KY 40769, USA.\\$^{2}$ Department of Computer Science \& Cybersecurity, Capitol Technology University,  MD 20708, USA.\\* Corresponding author: \href{mailto:hsharif@captechu.edu}{hsharif@captechu.edu}}}
\date{}

\begin{document}
\maketitle

\begin{abstract}
Credit-risk models are commonly compared using discrimination and classification metrics, even when their operational use is to prioritize a limited number of applications for further assessment. This study compares Random Forest (RF) and Logistic Regression (LR) under equal review capacity, with the primary analysis conducted on the South German Credit dataset. The 200-observation test cohort contains 60 historically bad-credit and 140 good-credit cases; at a 20\% review capacity, each model selects 40 applications. RF identifies 28 bad-credit cases and LR identifies 27, corresponding to precision values of 70.0\% and 67.5\% and recall values of 46.7\% and 45.0\%, respectively. The paired, class-stratified bootstrap interval for the RF-minus-LR difference is $[-4,+5]$ cases, and the exact paired comparison does not establish a statistically significant difference. Results across five review capacities likewise show small, capacity-dependent differences. Three additional public datasets provide supplementary evidence, but their labels represent different targets: historical approval decisions in Australia and Japan and next-month payment default in Taiwan. RF identifies 27 more defaults than LR in the Taiwanese test cohort at a 1,200-case review quota, although the cohort-level McNemar result does not remain below 0.05 after Holm correction. Calibration and cost-threshold analyses further show that probability-based decisions can produce workloads different from an exact-quota policy. The findings support evaluating credit-screening models at operationally comparable review volumes and reporting uncertainty, while not establishing general RF superiority or realized financial benefit. The German test cohort had been examined in earlier analyses, so the results are retrospective rather than a fully independent confirmatory evaluation.
\end{abstract}

\section{Introduction}\label{sec:introduction}
Credit-scoring systems estimate the risk associated with lending to an applicant and support decisions throughout the credit life cycle. Logistic regression (LR) remains an established benchmark because its functional form is comparatively transparent and its coefficients can be related to applicant characteristics. More flexible methods, including Random Forest (RF), can represent nonlinearities and interactions without requiring them to be specified in advance. Comparative studies have evaluated these and other methods across credit datasets, but relative performance depends on the data, target definition, modelling choices, and evaluation protocol \cite{hand1997classification,crook2007developments,baesens2003benchmarking,lessmann2015benchmarking,breiman2001randomforests}.

A central issue is that the usual predictive metrics do not, by themselves, describe the workload generated by a model. In many screening settings, a score is used to prioritize cases for additional assessment, but staff can investigate only a limited number of applications. A model that identifies more adverse cases by referring substantially more applicants may not be preferable when the competing model is required to operate within the same review budget. Thus, the operational comparison is not simply whether one model has a higher area under the receiver-operating-characteristic curve (ROC AUC), but whether it identifies more adverse cases among the same number of reviewed applications.

This distinction is illustrated by the initial South German Credit experiment motivating the present analysis. Under the original probability-threshold configurations, RF identified 53 of the 60 bad-credit cases while referring 134 applications; LR identified 27 while referring 41. These referral volumes are too different to support a like-for-like comparison of screening yield. The additional adverse cases identified by RF were obtained with a much larger review queue. The primary question is therefore:

\begin{quote}
For the same held-out batch of 200 applications and a fixed review capacity of 40, does RF or LR prioritize more historically bad-credit cases?
\end{quote}

We answer this question by fitting both models on the same development observations, scoring the same held-out applications, and independently selecting the 40 highest-scoring applications from each model. The primary estimand is the difference in the number of adverse cases captured by the two top-40 queues. This exact-quota policy fixes workload by construction and isolates comparative ranking yield at the specified capacity. It does not require the predicted probabilities to be calibrated, although probability quality matters for policies that use numerical probability thresholds.

We therefore distinguish three related but non-equivalent questions. First, \emph{ranking effectiveness} asks how many observed adverse cases are found within a fixed-size queue. Second, \emph{probability calibration} asks whether predicted probabilities correspond to observed event frequencies. Third, \emph{cost-threshold decision-making} maps probabilities and an assumed error-cost ratio to referrals, with no guarantee that the resulting workload equals a specified capacity. Cost-sensitive decision theory formalizes the role of asymmetric error costs, but a hypothetical cost ratio is not itself evidence of realized economic value \cite{elkan2001costsensitive,viaene2005costsensitive,drummond2006costcurves}. We examine calibration and threshold-based policies as supplementary analyses, not as substitutes for the fixed-capacity comparison.

Statistical uncertainty is also central. In a finite test cohort, a difference of one or two captured events may be sensitive to which cases happen to be observed. Because both models are evaluated on the same applicants, uncertainty estimation should preserve the paired predictions and outcomes. We use paired bootstrap procedures and exact comparisons, while distinguishing uncertainty conditional on the fitted models from sensitivity to the development sample. These analyses are not interchangeable: a test-set bootstrap does not account for refitting variability, and a training bootstrap evaluated on a fixed test cohort does not create an independent test population \cite{efron1979bootstrap,dietterich1998statistical,mcnemar1947sampling}.

The primary South German Credit analysis is supplemented by evaluations on public Australian, Japanese, and Taiwanese datasets. These datasets do not measure a single common outcome. The Australian and Japanese labels represent historical credit-approval decisions, whereas the Taiwanese label represents next-month payment default among existing credit-card account holders. The German data record historical repayment outcomes and have a deliberately enriched bad-credit fraction. We therefore report each cohort separately and treat the cross-dataset results as evidence about procedural portability across heterogeneous credit-related tasks, not as a pooled estimate or a direct comparison of equivalent adverse events.

The study makes four bounded contributions:
\begin{enumerate}
  \item It provides a paired, exact-quota comparison of RF and LR at a fixed review capacity of 40 out of 200 applications, using adverse-event capture as the primary outcome.
  \item It quantifies uncertainty in the difference between the two queues and examines sensitivity to review capacity and development-sample composition.
  \item It separates ranking-based review selection from probability calibration and cost-threshold policies, showing why these decision rules can yield different workloads.
  \item It reports supplementary cohort-specific results across three additional public datasets while preserving differences in their target definitions and data limitations.
\end{enumerate}

The study does not evaluate the causal effect of human review, observe post-review interventions, or estimate realized losses avoided. The selected cases are retrospective, model-generated review candidates. Moreover, the German test cohort had been inspected in earlier analyses; it is therefore not a fully untouched confirmatory holdout. These qualifications delimit the claims that can be drawn from the reported results. Section~\ref{sec:related_work} reviews the relevant literature; Section~\ref{sec:methodology} describes the datasets and evaluation design; Section~\ref{sec:results} reports the findings; and Sections~\ref{sec:discussion} and~\ref{sec:conclusion} interpret the evidence and its limitations.

\section{Related Work}
\label{sec:related_work}

\subsection{Credit-Risk Classification and Predictive Model Comparison}

Credit scoring has traditionally been formulated as a binary classification
problem in which applicants are assigned to risk categories according to
their estimated likelihood of default or other adverse credit outcomes.
Logistic regression (LR) has long served as a standard approach because of
its statistical interpretability, relatively straightforward implementation,
and suitability for probability estimation. Its established role in consumer
credit scoring is documented in early reviews by
Hand and Henley~\cite{hand1997classification} and Crook et
al.~\cite{crook2007developments}. Subsequent benchmarking studies have
compared LR with a broader range of statistical and machine-learning
classifiers, demonstrating that predictive performance depends on the
dataset, modelling assumptions, and evaluation methodology
\cite{baesens2003benchmarking,lessmann2015benchmarking}.

Random Forest (RF), introduced by Breiman~\cite{breiman2001randomforests},
provides a nonlinear ensemble-learning approach based on multiple
decision trees. By combining predictions across trees, RF can represent
nonlinear relationships and interactions among explanatory variables
without requiring these relationships to be specified explicitly.
These properties make it a relevant alternative to conventional
regression-based credit-scoring models. Nevertheless, the use of more
complex learning algorithms does not guarantee consistent improvements
in credit-risk prediction. Comparative research has shown that the
relative performance of traditional and machine-learning approaches
varies across datasets and experimental settings
\cite{lessmann2015benchmarking,gunnarsson2021deepcredit}.

Recent reviews further demonstrate the expansion of machine learning
in financial credit scoring. Montevechi et al.~\cite{montevechi2024review}
surveyed machine-learning approaches for consumer credit-risk modelling
and discussed their potential benefits as well as the requirements for
responsible adoption. Ayari et al.~\cite{ayari2026review} systematically
reviewed research published between 2018 and 2024, identifying major
machine-learning approaches, their strengths, and their limitations.
More recent work has also emphasized that model selection should
consider predictive performance alongside stability, calibration, and
interpretability rather than relying exclusively on classification
accuracy \cite{aboulmaouda2026comparison,mallireddy2026evaluation}.

Although these studies provide substantial evidence concerning the
predictive capabilities of alternative credit-scoring models, conventional
benchmarking generally emphasizes aggregate classification or ranking
metrics. Such measures are informative about overall model performance,
but they do not necessarily establish which model is more useful when
a lending institution can manually investigate only a limited number
of applications. This distinction motivates an evaluation based not
only on predictive discrimination but also on the number of adverse
cases identified within a specified review capacity.

\subsection{Cost-Sensitive Learning and Capacity-Constrained Screening}

The consequences of classification errors in credit-risk assessment
are asymmetric. Incorrectly classifying a creditworthy applicant as
high-risk may result in an unnecessarily rejected application, whereas
classifying a high-risk applicant as creditworthy may expose the lender
to potential financial loss. Consequently, conventional classification
objectives that treat all errors equally may not adequately represent
the operational and financial consequences of credit decisions.
Cost-sensitive learning addresses this issue by incorporating the
relative costs of different prediction errors into the learning or
decision-making process \cite{elkan2001costsensitive,viaene2005costsensitive}.

For a binary classification problem, let \(C_{\mathrm{FP}}\) denote
the cost of a false positive and \(C_{\mathrm{FN}}\) the cost of a
false negative. Under a simplified expected-cost decision framework,
an applicant is assigned to the adverse class when the estimated
probability of that class exceeds the corresponding cost-dependent
threshold:

\[
\hat{y}(x) =
\left\{
\begin{array}{ll}
1, & \text{if } p(x) >
\frac{C_{\mathrm{FP}}}
{C_{\mathrm{FP}} + C_{\mathrm{FN}}}, \\[8pt]
0, & \text{otherwise}.
\end{array}
\right.
\]

This formulation illustrates why the default classification threshold
of 0.5 is not necessarily appropriate when the costs of classification
errors differ. Cost curves and related evaluation approaches provide
additional ways to examine classifier performance under varying
misclassification-cost conditions \cite{drummond2006costcurves}.

More recent research has extended cost-sensitive learning to
credit-default prediction. Xing et al.~\cite{xing2024instancecost}
investigated instance-dependent misclassification costs, demonstrating
the relevance of accounting for differences in the consequences of
prediction errors across individual credit applicants. The cited work illustrates that cost-sensitive learning can make the decision rule depend on applicant-specific error costs; it does not directly evaluate a fixed review-capacity policy.

However, cost-sensitive classification and capacity-constrained
screening represent related but distinct decision settings. In
cost-sensitive classification, a decision threshold is selected
according to specified error costs or an optimization objective.
In capacity-constrained screening, the institution has a predetermined
number of applications that can be reviewed, regardless of the
absolute probability estimates produced by the model.

Let \(N\) denote the number of applications and \(K\) the number of
applications that can be referred for manual review. For model \(m\),
the selected review set can be defined as

\[
S_m(K)=
\operatorname{TopK}
\left(
\{p_m(x_i)\}_{i=1}^{N}
\right),
\]

where \(p_m(x_i)\) is the estimated probability that application
\(i\) belongs to the adverse class. The number of historically
adverse cases captured within the review capacity is then

\[
H_m(K)=
\sum_{i\in S_m(K)} y_i,
\]

where \(y_i=1\) denotes an adverse outcome and \(y_i=0\) otherwise.

This top-\(K\) formulation evaluates a model according to its ability
to prioritize adverse cases within a fixed review budget. Unlike
threshold-based classification, it does not require a predetermined
probability cutoff. It instead compares the relative ordering of
applicants and selects the highest-risk \(K\) cases. Consequently,
two models with different classification thresholds may still be
compared under exactly the same operational review constraint.

The distinction is important for institutions that use automated
models to prioritize applications for subsequent human assessment.
A model that achieves a higher AUC or overall accuracy does not
necessarily identify more adverse cases within the first \(K\)
referrals. Therefore, aggregate predictive metrics should be
complemented by direct measurements of screening effectiveness
at the operationally relevant capacity.

\subsection{Probability Calibration and Decision Reliability}

A credit-scoring model commonly produces estimated probabilities
rather than only categorical predictions. The reliability of these
probabilities is important when decisions depend on the magnitude
of estimated risk, expected financial loss, or a cost-sensitive
decision threshold. A model is calibrated when its predicted
probabilities correspond, on average, to the observed frequencies
of the associated outcomes.

The Brier score provides a commonly used measure of probabilistic
prediction error by calculating the mean squared difference between
predicted probabilities and observed binary outcomes
\cite{brier1950verification}. Calibration can also be assessed
through reliability diagrams and other comparisons between predicted
and observed event frequencies. Research on probabilistic prediction
has demonstrated that classifiers with strong discrimination do
not necessarily produce reliable probability estimates
\cite{niculescu2005calibration}.

Several approaches have been developed to improve probability
calibration. Platt scaling applies a parametric transformation to
model scores to obtain probability estimates
\cite{platt1999probabilistic}. Other methods transform classifier
outputs using observed outcome frequencies or nonparametric
procedures \cite{zadrozny2002probabilities}. Niculescu-Mizil and
Caruana~\cite{niculescu2005calibration} compared the probability
estimates produced by different supervised-learning methods and
highlighted the importance of evaluating probability quality
separately from classification accuracy. More recent work has
continued to investigate calibration in modern machine-learning
models, including neural networks \cite{guo2017calibration}.
In credit scoring, probability calibration is also relevant to
the conversion of model scores into estimates suitable for
financial and regulatory applications.

Recent credit-risk research reinforces this distinction. For
example, Garcin and St\'ephan~\cite{garcin2026sure} examined
probability calibration in neural-network-based credit scoring,
while Mallireddy et al.~\cite{mallireddy2026evaluation} included
calibration, stability, and discrimination measures in a broader
credit-model validation framework.

An important distinction arises between probability calibration
and fixed-capacity ranking. If a calibration procedure applies a
strictly increasing transformation to all predicted scores, the
relative ordering of applicants remains unchanged. Consequently,
the selected top-\(K\) review set also remains unchanged, apart
from possible implementation effects involving tied scores.
In contrast, calibration can change the decisions produced by
a fixed probability threshold because the numerical probability
values may change even when their ordering is preserved.

Thus, calibration and fixed-capacity screening address different
aspects of model reliability. Calibration evaluates whether
predicted probabilities accurately represent observed outcome
frequencies, whereas top-\(K\) screening evaluates whether the
model prioritizes adverse cases effectively within a specified
review capacity. Both are relevant to credit-risk applications,
but neither should be treated as a substitute for the other.

\subsection{Statistical Uncertainty and Comparative Evaluation}
Differences in observed classification or screening performance
do not necessarily indicate meaningful differences in the
underlying predictive capabilities of two models. This issue
is particularly important when evaluation is conducted on a
finite held-out sample. A small difference in the number of
adverse cases identified may arise from sampling variability
rather than a consistent advantage of one learning algorithm.

Statistical comparison of classification algorithms has a
substantial methodological literature. Dietterich~\cite{dietterich1998statistical}
examined approximate statistical tests for comparing supervised
classification algorithms and discussed the limitations of
commonly used procedures. McNemar's test provides a paired
comparison of two classifiers based on their disagreements in
binary predictions \cite{mcnemar1947sampling}. However, such
tests are designed for paired classification outcomes and
should not automatically be applied to every comparison of
ranked review queues or top-\(K\) selections.

Bootstrap methods provide an alternative approach to estimating
sampling uncertainty. Originally developed by Efron~\cite{efron1979bootstrap},
the bootstrap estimates the sampling distribution of a statistic
by repeatedly resampling observations from the available data.
For a comparison between two models evaluated on the same
held-out observations, paired resampling is particularly
important because it preserves the correspondence between
the predictions and outcomes of the competing models.

In a capacity-constrained evaluation, the comparison should
therefore be based on the difference in the number of adverse
cases captured under the same review budget. Let

\[
\Delta(K)=H_{\mathrm{RF}}(K)-H_{\mathrm{LR}}(K)
\]

represent the difference between the numbers of adverse cases
identified by Random Forest and Logistic Regression at capacity
\(K\). A paired bootstrap procedure can be used to estimate
the uncertainty associated with this difference by repeatedly
resampling the held-out applications and recomputing both
models' top-\(K\) selections within each resample.

This approach provides an estimate of the variability of the
observed screening advantage and allows confidence intervals
to be reported alongside the point estimate. The interpretation
of such intervals should remain consistent with the resampling
design, particularly when the review capacity is defined as a
fixed proportion of the resampled evaluation population.

Research on statistical comparison across multiple datasets
also emphasizes the importance of selecting tests that reflect
the experimental design and dependence structure
\cite{demsar2006statistical,nadeau2003inference}. When several
datasets are used, performance differences should be interpreted
in relation to their distinct sample sizes, outcome definitions,
class distributions, and data-generation settings. A result
observed on one dataset should not automatically be generalized
to other credit-risk populations.

\subsection{Research Gap and Positioning of the Present Study}
The literature reviewed above establishes that credit-scoring performance should be assessed from several perspectives. Benchmarking studies compare the discrimination of LR, tree ensembles, and other classifiers; cost-sensitive learning formalizes the effect of asymmetric error consequences; calibration research distinguishes probability reliability from ranking; and statistical-comparison work addresses uncertainty and dependence in model evaluation. Recent reviews continue to emphasize that model selection requires more than a single discrimination metric \cite{montevechi2024review,ayari2026review,aboulmaouda2026comparison}.

These strands of research motivate, but do not replace, an operationally constrained comparison. A threshold-based classifier may refer different numbers of applicants from a competing model, while a fixed-capacity workflow must allocate the same number of review slots regardless of the score scale. The relevant estimand is therefore the difference in adverse cases captured by two equal-sized queues at a specified capacity. This is a decision-policy comparison built on model scores; it is not a new learning algorithm, a claim that top-$K$ ranking is novel in itself, or a demonstration that human review causally prevents default.

The present study applies this perspective to RF and LR on the South German Credit benchmark. It reports the top-$K$ event-capture difference, paired uncertainty estimates, and sensitivity across several review capacities. Calibration and cost-threshold analyses are included to demonstrate how probability-based policies differ from an exact-quota policy. Three additional datasets are used as heterogeneous case studies, not as interchangeable replications: their event labels describe historical approval decisions or subsequent payment default, and their sample sizes and data limitations differ materially.

The contribution is consequently empirical and evaluative. It illustrates how conclusions about model substitution can change when review workload is controlled, and it makes the uncertainty and target-definition limitations explicit. The results should be interpreted as retrospective evidence about ranking yield on the observed cohorts. They do not establish a universally superior classifier, population-level economic gains, or fairness in lending decisions.

\section{Methodology}\label{sec:methodology} 
This section presents the datasets and preprocessing procedures, experimental design, model configurations, and evaluation protocols. It also details the implementation of the classification models, decision-threshold selection strategies, probability calibration procedures, and performance assessment criteria, with particular emphasis on evaluating predictive effectiveness, screening efficiency, and the economic implications of credit-risk classification.

\subsection{Datasets and Cohort-Specific Evaluation}\label{subsec:datasets}
We evaluated the two models using four publicly available credit
datasets from Germany, Australia, Japan, and Taiwan. These datasets
represent different stages of the credit decision process and
therefore do not share an identical outcome definition. The
Australian and Japanese datasets record historical credit
decisions, whereas the German and Taiwanese datasets describe
observed credit outcomes. We retained these distinctions when
constructing the target variables and interpreting the results.
Both models were evaluated separately within each additional
cohort using identical cohort-specific data partitions and
feature sets to support consistent comparisons.

\paragraph{German Credit Dataset.}
The public South German Credit dataset contains 1,000 credit
records collected during 1973--1975, with 20 predictors and
300 bad-credit outcomes. The source deliberately overrepresents
bad credits relative to their prevalence in the original
population. The source documentation reports that the historical bad-credit prevalence in the underlying population was substantially lower (approximately 5\% \cite{groemping2019southgerman}), so the 30\% event fraction in this benchmark is not a population-representative prior. Consequently, precision, calibration, and normalized cost values reported on this sample should not be transported directly to a contemporary lending population without prevalence adjustment and external validation. According to the corrected code table, the variable
\texttt{kredit} assigns 0 to bad credit and 1 to good credit.
We reversed this coding so that bad credit represented the
positive class throughout the evaluation. The target describes
a recorded historical credit outcome rather than default within
a fixed contemporary observation horizon. The original dataset
contained no missing cells or exact duplicate records
\cite{ucisouthgerman2019}.

We retained the archived stratified partition generated with
random seed 42, comprising 800 development observations and
200 held-out test observations. The development partition
contains 240 bad-credit and 560 good-credit cases, whereas
the test partition contains 60 bad-credit and 140 good-credit
cases. The original analysis excluded age, foreign-worker
status, and the combined personal-status/sex variable from
model fitting. Both models used the same remaining inputs,
including credit amount and duration, together with derived
indicators representing credit history, short employment,
and installment burden. These derived indicators were
constructed consistently for both models. Excluding
demographic or potentially sensitive attributes, however,
does not by itself establish equitable model performance.

The development partition was used for model fitting and
selection, while the held-out test partition was reserved
for final evaluation. This separation preserves the
distinction between model-development results and
out-of-sample test performance.

\paragraph{Australian Statlog Credit Dataset.}
The Australian Statlog Credit dataset contains 690 anonymized
credit applications. The archived mirror file contains 15 finite
numeric fields (including the class label), with 383 coded zeros
and 307 coded ones in the final column. We assigned the 383
observations belonging to coded class 0 to the positive target
class, consistent with the documented negative-class count.
The feature representation followed the original source
coding and comprised six numeric and eight categorical
features \cite{quinlan1987}.

The released Statlog file contains no explicit missing
entries. Its accompanying documentation reports that 37
records had one or more missing values before distribution
and that continuous attributes were mean-imputed while
categorical attributes were mode-imputed. Because the original
missing-cell mask and the samples used to calculate those
replacement values are unavailable, we could not repeat these
substitutions within the training folds. We therefore retain
this upstream-preprocessing limitation and do not claim to have
verified the original imputation calculations over all 690
records. The anonymized class labels represent historical
credit decisions and do not establish whether applicants
subsequently repaid their obligations. The available attributes
also do not support reliable identification of protected groups.

\paragraph{Japanese Credit Dataset.}
For Japan, we used Sano's 125-person \texttt{credit.lisp}
dataset, which provides explicit lists of granted and
declined credit applications \cite{sano1992}. We selected
this source instead of the 690-row \texttt{crx} file also
distributed with the Japanese archive to avoid potentially
duplicating the Australian benchmark.

The positive target represented historical credit refusal.
Six predictors described employment, the purchased item,
deposit, monthly payment, repayment term, and employment
tenure. We excluded personal identifiers, age, sex,
marital-status indicators, regional indicators, and all
expert decision rules from model fitting. In particular,
the expert decision rules were not used as predictive
features, thereby avoiding direct reliance on predefined
decision logic when predicting historical refusal.

In the 125-subject \texttt{credit.lisp} file, the predicate
\texttt{numb\_of\_years\_in\_company} was asserted for
124 subjects. The fact is absent for subject s15; genuine
zero-tenure values were retained as zeros. Subject s15 was
assigned to the development partition and served as a
validation observation in the first fold. We treated the
absent fact as missing and imputed the median estimated
within each training partition. The observed training median
was five years in each of the five folds and in the complete
development partition. No test observation contributed to
an imputation value.

\paragraph{Taiwan Credit Card Dataset.}
The Taiwan dataset comprises 30,000 existing credit-card
accounts, including 6,636 instances of default payment
in the following month. The positive target represented
next-month default among existing account holders
\cite{yeh2009,yehlien2009}.

Both models used the credit limit, education, repayment
status, billing amounts, and payment histories as
predictors. Education and the six repayment-status
codes were one-hot encoded, while numeric variables
were standardized. Account identifier, age, sex, and
marital status were excluded from model fitting.
Categorical encoding and numerical standardization
were incorporated into the model-development
preprocessing procedure, with transformation
parameters estimated using training observations
only and subsequently applied to the corresponding
evaluation observations.

The Taiwan outcome represents subsequent payment
default on an existing credit-card account. It is
therefore conceptually different from both historical
loan-application decisions and the German bad-credit
classification outcome.

\paragraph{Cohort-Specific Evaluation Protocol.}
For each additional cohort, we fitted both models
independently using the corresponding dataset and
feature representation. We employed a stratified
80/20 development--test partition generated with
random seed 42. The development partition was further
evaluated using five stratified folds. Both models
used identical partitions within each cohort,
ensuring that their comparisons were based on
the same observations and outcome distributions.

All cohort-specific preprocessing steps that could be reconstructed from the available source data were incorporated into the corresponding training procedures. In particular, missing-value imputation, categorical encoding, and numerical standardization were fitted using training observations rather than evaluation observations, where applicable. The Australian dataset remains an exception because the data were distributed with missing values already replaced by means or modes.

Finally, the positive-class definitions were
preserved separately across cohorts: bad credit
for Germany, the designated coded class for
Australia, historical credit refusal for Japan,
and next-month default for Taiwan. Accordingly,
the resulting performance estimates should be
interpreted in the context of their respective
outcome definitions rather than as measurements
of a single interchangeable credit-risk target.

\subsection{Experimental Design}
\subsubsection{Overall Experimental Framework}
The experimental design investigates whether Random Forest (RF) provides a meaningful improvement over Logistic Regression (LR)
for credit-risk screening when both models operate under an identical manual-review capacity. Rather than relying exclusively
on conventional classification metrics, the primary evaluation focuses on the number of historically adverse cases identified
among a fixed number of applications selected for review. This design reflects an operational setting in which a lending
institution cannot manually investigate every application and must therefore prioritize cases according to their estimated
credit risk.

The experiments compare the two classifiers using identical development and evaluation observations within each dataset.
Both models are trained using the same development data and subsequently generate risk scores for the same held-out
applications. These scores are used to rank the applications in descending order of estimated adverse-outcome probability.
For the primary analysis, the highest-ranked applications are selected until the predefined review capacity is reached.
This paired experimental design ensures that differences in screening performance are attributable to the models'
relative prioritization of the same evaluation cases rather than differences in the evaluation population or referral
volume.

\subsubsection{Workload Specification Without Test-Set Labels}
The primary retrospective scenario uses a review capacity of 20\% of incoming applications, corresponding to 40 applications in a batch of 200. This capacity was motivated by the original logistic-regression workload of 41 referrals out of 200 applications. The five review budgets (5\%, 10\%, 20\%, 30\%, and 40\%) were fixed for the present extension. Because analysts had examined the German evaluation outcomes in earlier analyses, the test cohort should not be described as untouched before the equal-capacity question was formulated. The review budgets are therefore treated as retrospective evaluation scenarios, not as a fully prospective confirmatory design. Model fitting and numerical threshold estimation were performed using development data; the test outcomes were used to evaluate, not optimize, the reported test-set yields.

Two complementary referral policies are evaluated. The first is an \textit{exact-quota ranking policy}, under which the \(k\) highest-scoring applications in an incoming batch are selected for manual review, where
\begin{equation}
    k = \lfloor qn \rfloor,
    \label{eq:review_quota}
\end{equation}
where \(q\) denotes the prespecified review-capacity fraction, \(n\) represents the batch size, and \(\lfloor \cdot \rfloor\) denotes the floor function. Ties are resolved deterministically using the original row index. Consequently, the selection procedure depends exclusively on model scores and row indices, without requiring knowledge of the applicants' actual credit outcomes. For the primary scenario, a batch of 200 applications with a 20\% review capacity results in the selection of exactly 40 applications. The realized score boundary is determined by the fortieth-highest score and may vary across models and incoming batches. Operationally, this policy requires the organization to score and rank the complete application batch before initiating the review process.

For the separate cost-based cutoff search, the implementation evaluated 181 thresholds from 0.050 through 0.950 in increments of 0.005. It minimized the empirical objective $5\,FN+FP$. If multiple thresholds attained the same minimum, the implementation preferred the higher F1 score, then the threshold closest to 0.5, and finally the smaller threshold. The selected cutoff was retained at full precision when applied to the test scores.

The second policy employs a \textit{fixed numerical decision threshold} estimated from pooled out-of-fold (OOF) prediction scores generated on the development dataset. For the primary 20\% capacity scenario, the threshold for each model is determined by the 160th-highest score among the 800 development observations, thereby approximating the intended referral proportion while preserving a numerical decision boundary. Following this estimation, each model is refitted using the complete development dataset, and its corresponding threshold is applied unchanged to the independent test batch. Unlike the exact-quota policy, this approach supports application-level decision-making without requiring the simultaneous ranking of an entire incoming batch. However, because the score distribution may differ between development and test populations, the realized number of referrals is not necessarily equal to 40. Evaluating both policies therefore distinguishes the effect of estimating a fixed decision threshold from the operational requirement of enforcing an exact review-capacity constraint.

\subsubsection{Estimates and Uncertainty Quantification}
The evaluation distinguishes among true positives (TP), false positives (FP), and false negatives (FN). Here, TP represents bad-credit applications correctly referred for manual review, FP represents good-credit applications unnecessarily referred for review, and FN represents bad-credit applications that are not referred. For a held-out cohort of size $N$, let $n_1$ and $n_0$ denote the numbers of adverse and non-adverse observations, respectively, where $N=n_1+n_0$. In the German test cohort, $n_1=60$ and $n_0=140$. Recall, precision, and the false-positive rate (FPR) at a review quota $k$ are calculated as

\begin{equation}
\mathrm{Recall@}k = \frac{\mathrm{TP}}{n_1}.
\label{eq:recall}
\end{equation}

\begin{equation}
\mathrm{Precision@}k = \frac{\mathrm{TP}}{k}.
\label{eq:precision}
\end{equation}

\begin{equation}
\mathrm{FPR@}k = \frac{\mathrm{FP}}{n_0}.
\label{eq:fpr}
\end{equation}

Here, \(k\) denotes the number of applications selected for review under the corresponding policy. The denominators \(n_1\), \(n_0\), and \(N\) are cohort-specific. To incorporate the asymmetric consequences of credit-risk classification, an illustrative misclassification cost is defined as

\begin{equation}
    \mathrm{Cost}_{5:1}
    =
    \frac{5\,\mathrm{FN}+\mathrm{FP}}{N}.
    \label{eq:misclassification_cost}
\end{equation}

The 5:1 relative loss ratio assigns five times greater weight to an undetected bad-credit application than to an unnecessary referral of a good-credit application. This weighting is adopted as a prespecified experimental assumption for the present study. The resulting cost is expressed in normalized, dimensionless units and should not be interpreted as an actual monetary loss or an empirically estimated financial cost. The denominator $N$ is the number of held-out cases in the relevant cohort; for the German experiment, $N=200$.

Uncertainty in the test-set performance estimates is assessed using paired, stratified bootstrap resampling. Specifically, the Random Forest (RF) and Logistic Regression (LR) predictions are retained as paired observations for each applicant across 10,000 bootstrap replicates. Within each German bootstrap replicate, 60 bad-credit and 140 good-credit observations are independently sampled with replacement, preserving the original test-set class composition. Both models are subsequently reranked within the same resampled cohort, and the prespecified review quota is applied to each resulting score distribution. The 2.5th and 97.5th empirical percentiles of the bootstrap distributions are reported as pointwise 95\% percentile intervals. These intervals quantify test-sample uncertainty conditional on the fitted models and the observed class composition; they do not account for variability arising from model retraining or alternative population prevalences.

Training-sample sensitivity is examined separately through 300 paired bootstrap resamples of the 800 development observations. For each replicate, both RF and LR models are refitted using the same resampled development dataset and evaluated against the unchanged test cohort. Their respective test-set predictions are then reranked, and the prespecified review quota is reapplied. The resulting distributions characterize the sensitivity of the comparative referral outcomes to variation in the development sample. For the 300 training-bootstrap differences, the reported 95\% interval uses the empirical inverse-CDF 2.5th and 97.5th percentiles (rather than linearly interpolated quantiles). This analysis complements the test-set bootstrap by incorporating model-fitting variability rather than conditioning exclusively on the originally fitted models.

For the primary statistical comparison, a two-sided exact test is conducted by conditioning on the two referral queues, their overlap, and the total number of bad-credit outcomes among applications selected by only one model. Fisher's exact test is used to compare the bad-credit and good-credit counts in the two mutually exclusive referral groups, under the null hypothesis that credit outcomes are exchangeable between these groups. This analysis focuses on whether the models identify different concentrations of bad-credit applications among the cases uniquely referred by each model. As a complementary paired analysis, an exact McNemar test is conducted among the bad-credit observations to assess differences in referral decisions for this class. This provides a sensitivity analysis based on paired referral outcomes rather than the composition of the exclusive referral groups. Holm's step-down procedure is applied separately to two testing families. For the German capacity analysis, the five two-sided Fisher exact tests comparing bad- and good-credit outcomes in the mutually exclusive referral portions are adjusted across the five review capacities. For the cross-cohort event-capture analysis, the four two-sided exact McNemar tests are adjusted across Germany, Australia, Japan, and Taiwan. The German capacity-specific McNemar results are reported as paired sensitivity analyses and are not substituted for the Fisher tests in Table~\ref{tab:capacity_sensitivity}. Bootstrap intervals remain pointwise and are not adjusted to provide simultaneous coverage. The bootstrap intervals, training-sample sensitivity analysis, and hypothesis tests address distinct sources of uncertainty and should therefore be interpreted as complementary rather than interchangeable statistical assessments.

\subsubsection{Data Preprocessing and Model Development}
Before model development, the datasets are examined for
missing values, duplicate observations, inconsistent data
types, and differences in predictor representation. Numerical
and categorical variables are processed according to their
respective data types. Nominal categorical predictors are
encoded using an appropriate categorical encoding procedure,
while numerical predictors are converted to numerical
representations. Where required, numerical standardization
is applied to Logistic Regression using parameters estimated
from the development data only. Random Forest does not
require numerical feature standardization.

All preprocessing transformations are estimated using
development observations and subsequently applied to the
held-out observations. This separation prevents information
from the evaluation partition from influencing model
development. The target variable is encoded consistently
within each dataset, with the adverse outcome explicitly
identified for the screening analysis.

Logistic Regression is included as a conventional and
interpretable statistical benchmark, while Random Forest
represents a nonlinear ensemble-learning approach. Both
models are developed using the same predictor information
and development observations within each dataset. Their
predicted probabilities are retained for subsequent ranking,
calibration, and decision-oriented analyses.

Both estimators used the same preprocessing pipeline within each training partition. Numeric predictors underwent median imputation and standardization; categorical predictors underwent most-frequent imputation and dense one-hot encoding, with previously unseen categories ignored during transformation. The preprocessing pipeline was fitted within the relevant training partition and then applied unchanged to its validation or test observations. Thus, numeric inputs supplied to both estimators were standardized.

The primary Random Forest used 250 bootstrap trees, Gini impurity, \texttt{max\_features="sqrt"}, \texttt{min\_samples\_split=2}, and \texttt{min\_samples\_leaf=5}. No maximum depth or maximum leaf count was imposed; the effective settings were \texttt{max\_depth=None}, \texttt{max\_leaf\_nodes=None}, and \texttt{max\_samples=None}. Bootstrap sampling was enabled, \texttt{ccp\_alpha=0}, and class weighting was not used, and the estimator used \texttt{random\_state=42} and \texttt{n\_jobs=1}. Logistic Regression used \texttt{C=1}, an intercept, the L-BFGS solver, tolerance 0.0001, a maximum of 2,000 iterations, \texttt{random\_state=42}, and no class weighting. The primary script did not pass a legacy \texttt{penalty} argument; \texttt{dual=False} and \texttt{fit\_intercept=True} were the resolved settings. In the December verification environment (scikit-learn 1.9.1), the resolved \texttt{l1\_ratio=0} setting corresponds to L2 regularization at finite C. A balanced Logistic Regression candidate was evaluated separately in the model-selection experiments and was not the primary LR estimator.

The environment used for the original analyses recorded NumPy 2.2.6, pandas 2.3.3, SciPy 1.16.3, scikit-learn 1.7.2, and imbalanced-learn 0.14.0; its Python version was not recorded. The December verification rerun used Python 3.12.16, NumPy 2.5.4, pandas 3.1.1, SciPy 1.18.1, scikit-learn 1.9.1, and threadpoolctl 3.7.0. These environments are reported separately because software defaults and implementation details can differ across versions.

\subsubsection{Fixed-Capacity Screening Protocol}
The primary experimental condition imposes a review capacity
of 20\% of the held-out evaluation population. For the
South German Credit experiment, this corresponds to reviewing
40 of the 200 held-out applications. Accordingly, each
classifier is required to select exactly 40 applications
with the highest estimated probabilities of belonging to
the adverse class.

Let \(N\) denote the number of held-out applications and
\(K\) the number of applications available for manual review.
For classifier \(m\), the selected review set is defined as

\[
S_m(K) =
\operatorname{TopK}
\left(
\{p_m(x_i)\}_{i=1}^{N}
\right),
\]

where \(p_m(x_i)\) denotes the estimated probability of
an adverse outcome for application \(i\). The number of
historically adverse cases captured by the model is

\[
H_m(K) =
\sum_{i \in S_m(K)} y_i,
\]

where \(y_i=1\) identifies an adverse historical outcome
and \(y_i=0\) identifies a non-adverse outcome.

The primary comparison is based on the difference in
screening yield:

\[
\Delta(K) =
H_{\mathrm{RF}}(K) -
H_{\mathrm{LR}}(K).
\]

A positive value indicates that RF identifies more
historically adverse cases than LR within the same review
capacity, whereas a negative value indicates an advantage
for LR. A value of zero indicates identical screening
yields, although the two models may still select different
individual applications.

For the primary South German Credit experiment,
\(N=200\) and \(K=40\). Both models therefore refer
exactly 40 applications, ensuring that the comparison
does not favor a classifier simply because it generates
a larger referral volume. The same capacity-based
principle is applied to the supplementary datasets,
with the review limit determined by the corresponding
evaluation population.

\subsubsection{Evaluation Metrics}
The primary evaluation metric is the number of historically
adverse cases identified within the fixed review capacity.
This measure directly represents the screening yield
achieved by each classifier under the specified operational
constraint.

The following supplementary measures are also considered:

\begin{itemize}
    \item \textbf{Precision at capacity:} the proportion of
    referred applications that correspond to historically
    adverse outcomes.

    \item \textbf{Recall at capacity:} the proportion of all
    historically adverse cases in the held-out population
    that are included in the review set.

    \item \textbf{Review rate:} the proportion of held-out
    applications referred for manual review.

    \item \textbf{ROC-AUC:} the model's overall ability to
    discriminate between adverse and non-adverse outcomes
    across classification thresholds.

    \item \textbf{Probability calibration:} the agreement
    between predicted probabilities and observed outcome
    frequencies, assessed using appropriate probabilistic
    evaluation measures.
\end{itemize}

These metrics provide complementary perspectives on model
performance. In particular, ROC-AUC evaluates overall
discrimination, whereas precision and recall at the
specified capacity measure the practical effectiveness
of the resulting review queue. Probability calibration
is examined separately because reliable probability
estimates are important for cost-sensitive decision-making
but are not equivalent to effective ranking under a
fixed review capacity.

\subsubsection{Capacity Sensitivity Analysis}
In addition to the primary 20\% review-capacity condition,
a capacity sensitivity analysis examines the comparative
screening performance of RF and LR across alternative
review budgets. The analysis considers capacities ranging
from 5\% to 40\% of the held-out evaluation population.
For each capacity, the highest-risk applications are
selected independently by each model, and the corresponding
numbers of historically adverse cases are calculated.

This analysis determines whether the relative performance
of the classifiers depends on the available review budget.
A model may perform favorably when only a small proportion
of applications can be investigated but provide a smaller
advantage, or even a disadvantage, when the review capacity
increases. Examining multiple capacities therefore provides
a more comprehensive assessment than relying on a single
operating point.

\subsubsection{Cost-Sensitive Decision Analysis and Calibration}
The fixed-capacity screening experiment is complemented
by a cost-sensitive analysis to examine the consequences
of alternative decision rules. Unlike the primary top-\(K\)
protocol, which fixes the number of applications referred
for review, cost-sensitive decision-making uses the
relative costs of classification errors to determine
whether an application should be assigned to the adverse
class or referred for further assessment.

Probability calibration is considered in this context
because the reliability of estimated probabilities can
influence decisions based on specified probability
thresholds. The analysis therefore distinguishes
changes in probability-based referral decisions from
changes in ranking-based top-\(K\) selections. In
particular, a strictly increasing calibration
transformation preserves the ordering of predicted
scores and therefore does not ordinarily change the
selected top-\(K\) applications, except where ties
or implementation-specific tie-breaking procedures
are involved.

\subsubsection{Interpretation of Statistical Comparisons}
The principal uncertainty interval estimates the variation in the fixed-capacity event-capture difference when applicants are resampled from the observed German test cohort, conditional on the fitted models and the observed class counts. The development bootstrap addresses a different question by varying the training sample while holding the test cohort fixed. The exact McNemar test compares paired referral decisions among adverse cases; Fisher's exact test describes the adverse-event composition of the mutually exclusive portions of the two queues. None of these procedures estimates performance under temporal drift or a new institution's applicant population. The five capacity-specific hypothesis tests are Holm-adjusted, whereas the bootstrap intervals remain pointwise. Cross-cohort tests are also Holm-adjusted, but their intervals are pointwise and their targets remain cohort-specific.

\subsubsection{Experimental Limitations}
The experiments evaluate retrospective model-generated
screening selections using historically observed
outcomes. The selected applications are hypothetical
referrals for manual review; the study does not observe
actual reviewer decisions, subsequent lending
interventions, changes in applicant behavior, loan
recoveries, or realized financial losses. Therefore,
the number of adverse cases captured by a model should
be interpreted as a retrospective screening measure
rather than a direct estimate of financial profit,
loss reduction, or causal improvement in lending
decisions.

Furthermore, the supplementary datasets represent
different credit-assessment settings and outcome
definitions. Their results are therefore interpreted
within their respective experimental contexts.
The findings are intended to establish whether
capacity-constrained screening provides a useful
complement to conventional predictive evaluation,
rather than to establish universal superiority
of one classification algorithm.

\section{Experimental Results}\label{sec:results}
This section reports the held-out screening results, beginning with the primary German fixed-capacity comparison and then examining calibration, threshold-based referral policies, and the three supplementary cohorts. The cost calculations are scenario-based summaries rather than estimates of realized financial outcomes.

\subsection{Screening Performance Under a Fixed Review Capacity}
\label{subsec:fixed_capacity_results}

The primary evaluation examines the screening performance of
Random Forest (RF) and Logistic Regression (LR) under a
constrained manual-review capacity. Two complementary
referral policies are considered: (1) transferring
probability cutoffs estimated from development data
unchanged to the held-out test set, and (2) enforcing
an exact review quota based on the relative ranking of
predicted risk probabilities. These policies address
different operational requirements and are therefore
evaluated separately. The analysis also examines the
effect of the original cost-selected probability
thresholds to illustrate why comparisons based on
unequal referral workloads can lead to different
conclusions from comparisons under a common review
capacity.

\subsubsection{Transfer of Development-Derived Probability Cutoffs}
\label{subsubsec:development_cutoff_transfer}

The first evaluation investigates whether probability
thresholds established during model development can be
transferred directly to previously unseen applications.
At a nominal development review quota of 20\%, RF
identified 100 of the 240 adverse outcomes, whereas
LR identified 98. The corresponding out-of-fold
probability cutoffs were 0.4602 for RF and 0.5608
for LR, respectively. These thresholds were retained
unchanged and applied to the predicted probabilities
of the held-out test observations, without adjustment
based on test-set outcomes.

Under this threshold-transfer policy, RF selected
41 applications from the test set, including 28
historically observed bad-credit cases. LR selected
39 applications, including 26 bad-credit cases.
Thus, RF identified two additional adverse cases
under the transferred development thresholds.
However, the resulting referral volumes differed
between the classifiers, with RF selecting two more
applications than LR.

This difference demonstrates that a probability
threshold corresponding to a nominal review quota
in the development data does not necessarily produce
the same referral volume when transferred to a
separate evaluation population. The number of
applications exceeding a fixed probability threshold
depends on the distribution of predicted probabilities
in the evaluation population. Consequently,
development-derived thresholds provide a means of
assessing the transferability of probability-based
decision rules, but do not guarantee an identical
operational review workload on unseen data.

\subsubsection{Results Under an Exact Review Capacity of 40 Applications}
\label{subsubsec:exact_40_reviews}

The primary capacity-constrained experiment addresses
the operational requirement that both classifiers
refer exactly the same number of applications for
manual review. The held-out test set contains
200 applications, and the review capacity is fixed
at 40 applications, corresponding to 20\% of the
evaluation population. For each classifier,
applications are ranked in descending order according
to their estimated probabilities of belonging to
the adverse class. The 40 highest-ranked applications
are then selected, independently of their observed
test outcomes.

Of the 40 applications selected by each model,
31 were common to both review queues. This shared
group included 24 historically observed bad-credit
cases. The remaining nine selections made by each
classifier differed. Among the nine applications
selected exclusively by RF, four were bad-credit
cases and five were good-credit cases. In contrast,
the nine applications selected exclusively by LR
comprised three bad-credit cases and six good-credit
cases. Therefore, the difference in screening yield
originated entirely from these 18 model-specific
selections, with RF identifying one additional
bad-credit case compared with LR.

Table~\ref{tab:results_40_reviews} summarizes the
held-out screening outcomes under the exact 40-review
constraint. Differences are calculated as RF minus LR,
and the reported 95\% confidence intervals are obtained
through paired, reranked bootstrap resampling.

\begin{table}[htbp]
\centering
\caption{Held-out screening outcomes under an exact
review capacity of 40 applications. Differences are
calculated as Random Forest minus Logistic Regression.
Confidence intervals are obtained using paired,
reranked bootstrap resampling.}
\label{tab:results_40_reviews}
\small
\setlength{\tabcolsep}{5pt}
\renewcommand{\arraystretch}{1.15}
\begin{adjustbox}{max width=\linewidth}
\begin{tabular}{lrrrr}
\hline
\textbf{Measure} &
\textbf{RF} &
\textbf{LR} &
\textbf{Difference} &
\textbf{95\% CI} \\
\hline
Bad cases found
    & 28 & 27 & $+1$ & $[-4,\,+5]$ \\

Good cases flagged
    & 12 & 13 & $-1$ & $[-5,\,+4]$ \\

Bad cases missed
    & 32 & 33 & $-1$ & $[-5,\,+4]$ \\

Recall
    & 46.7\% & 45.0\% & $+1.7$ pp
    & $[-6.7,\,+8.3]$ pp \\

Precision
    & 70.0\% & 67.5\% & $+2.5$ pp
    & $[-10.0,\,+12.5]$ pp \\

False-positive rate
    & 8.6\% & 9.3\% & $-0.7$ pp
    & $[-3.6,\,+2.9]$ pp \\

Cost per application
    & 0.860 & 0.890 & $-0.030$
    & $[-0.150,\,+0.120]$ \\
\hline
\end{tabular}
\end{adjustbox}
\begin{flushleft}
\footnotesize
RF: Random Forest; LR: Logistic Regression;
CI: confidence interval; pp: percentage points.
All differences are calculated as RF minus LR.
\end{flushleft}
\end{table}

RF identified 28 of the 60 historically bad-credit
applications, whereas LR identified 27. The
corresponding recall values were 46.7\% and 45.0\%,
respectively. In terms of precision, RF achieved
70.0\%, compared with 67.5\% for LR. RF also
flagged one fewer good-credit application and
missed one fewer bad-credit case. The reported
cost per application was 0.860 for RF and 0.890
for LR, yielding a difference of $-0.030$ in favor
of RF under the specified cost formulation.

Although the point estimates consistently favor
RF on these measures, the magnitude of the observed
differences is small. The one-case improvement in
captured adverse outcomes represents only a 1.7
percentage-point increase in recall and a 2.5
percentage-point increase in precision. Furthermore,
the paired bootstrap confidence interval for the
difference in captured bad-credit cases ranges
from $-4$ to $+5$, indicating that the observed
advantage is subject to considerable sampling
uncertainty.

\subsubsection{Comparison of Model-Specific Review Selections}
\label{subsubsec:exclusive_selection_analysis}

A further examination of the model-specific selections
provides insight into the source of the difference
between the two review queues. Both classifiers selected the same 31 applications
in common, including 24 bad-credit and seven good-credit
cases. Each model therefore selected nine additional
applications not selected by the other model. The RF-only
group contained four bad-credit and five good-credit cases;
the LR-only group contained three bad-credit and six
good-credit cases. These mutually exclusive groups account
for the entire one-case difference in event capture.

Among the nine RF-only selections, four represented
bad-credit cases and five represented good-credit cases;
three of the nine LR-only selections represented
bad-credit cases and six represented good-credit cases.
The two-sided Fisher exact test comparing these mutually
exclusive groups yielded $p=1.000$. The paired exact
McNemar test among the 60 bad-credit cases also yielded
$p=1.000$, based on four RF-only and three LR-only
captures. The Fisher test and McNemar test address
different estimands and should not be conflated.

These results do not provide statistically
significant evidence that either classifier
consistently identifies more adverse cases
within the specified review capacity. The findings
should nevertheless be interpreted cautiously:
the small number of discordant selections limits
the precision of the statistical comparison.
In particular, a nonsignificant result does not
establish that the two classifiers are statistically
equivalent.

\subsubsection{Comparison of Referral Policies}
\label{subsubsec:referral_policy_comparison}

\begin{figure}[htbp]
    \centering
    \includegraphicsorplaceholder[width=0.90\linewidth]{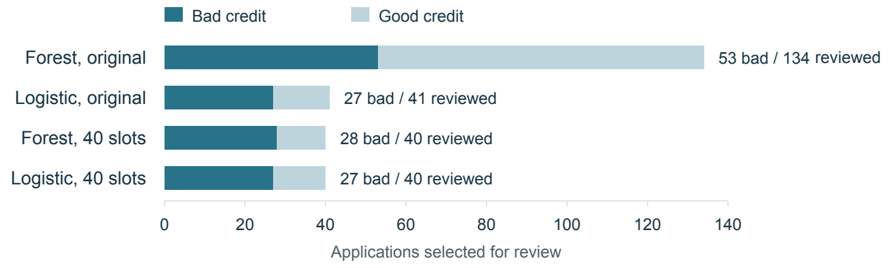}{2.1in}
    \caption{Comparison of screening outcomes under
the original unequal probability cutoffs
and an equal review-capacity policy. The original
cost-selected Random Forest cutoff (0.210) and fixed
Logistic Regression reference cutoff (0.500)
produced substantially different referral workloads.
Equalizing the review queues reduced the observed
difference in the number of bad-credit cases
identified from 26 to one.}
    \label{fig:threshold_vs_capacity}
\end{figure}

Figure~\ref{fig:threshold_vs_capacity} illustrates
the effect of referral-policy selection on the
observed screening performance of the two classifiers.
Under the original decision comparison, the RF cutoff
of 0.210 was selected by the cost-based procedure,
whereas the LR cutoff of 0.500 was a fixed reference
cutoff; only RF was cost-tuned in that comparison.
These cutoffs produced substantially different referral
workloads. Consequently, the difference in the
number of bad-credit cases identified under these
original thresholds was influenced by the unequal
numbers of applications selected for manual review.

The figure further demonstrates that equalizing
the review queues substantially changes this
comparison. When both classifiers are evaluated
under the same review capacity, the observed
difference in the number of bad-credit cases
identified decreases from 26 to one. Under the
exact-capacity policy, RF identifies 28 bad-credit
cases, compared with 27 identified by LR, while
both classifiers refer exactly 40 applications.
Thus, the substantially larger difference observed
under the original cost-selected thresholds does
not translate into a similarly large advantage
when both models operate under an identical
review budget.

The development-cutoff transfer experiment provides
a further perspective on this distinction. Using
the out-of-fold cutoffs of 0.4602 for RF and 0.5608
for LR, the models refer 41 and 39 applications,
respectively, and identify 28 and 26 bad-credit
cases. These results differ from those obtained
using the original cost-selected cutoffs and should
not be conflated with the comparison presented
in Figure~\ref{fig:threshold_vs_capacity}. The
two sets of thresholds arise from different
threshold-selection procedures and therefore
represent distinct probability-based referral
policies.

Taken together, the results show that threshold-based
and capacity-constrained screening answer different
operational questions. Transferring development-derived
probability thresholds unchanged evaluates the
transferability of probability-based decision rules
and their resulting workloads on unseen data.
By contrast, the exact-capacity policy fixes the
number of referrals and evaluates the relative
ranking effectiveness of each classifier under
the same operational review constraint. Importantly,
the exact-capacity policy selects applications
solely according to their predicted risk scores,
without using observed test outcomes to determine
the review queues.

\subsubsection{Overall Interpretation}
\label{subsubsec:overall_screening_interpretation}

Taken together, the results indicate that RF
achieved slightly higher screening yields than
LR under the evaluated referral policies. Under
the transferred development thresholds, RF
identified two additional bad-credit cases,
although it also generated a larger referral
queue. Under the exact 40-review constraint,
RF identified one additional bad-credit case
while maintaining precisely the same referral
volume as LR. Figure~\ref{fig:threshold_vs_capacity}
further illustrates why the original cost-selected
threshold comparison, which produced a much larger
observed difference, should be interpreted in
the context of the unequal workloads generated
by the two classifiers.

However, the paired bootstrap confidence intervals
include zero for all reported differences, and
the exact comparisons do not establish a
statistically significant advantage for either
classifier. The observed improvements in recall,
precision, and cost per application should
therefore be regarded as descriptive differences
rather than conclusive evidence of superior
predictive or operational performance.

The results also illustrate why conventional
classification metrics and threshold-based decisions
should be complemented by capacity-constrained
evaluation. A model's practical usefulness in
a limited-review environment depends not only
on its overall predictive discrimination but
also on its ability to rank adverse cases near
the top of the review queue. In this experiment,
The held-out German results illustrate the workload consequences
of these distinct policies. Under the original unequal-cutoff
comparison (RF 0.210; LR 0.500), RF referred 134 applications
and identified 53 bad-credit cases, whereas LR referred 41 and
identified 27. Development-derived quota cutoffs (RF 0.4602;
LR 0.5608) generated 41 and 39 referrals, identifying 28 and
26 bad-credit cases, respectively. Exact-quota ranking selected
40 applications per model and identified 28 (RF) and 27 (LR).
When both raw-score models used their separately cost-tuned
cutoffs (RF 0.210; LR 0.075), they referred 134 and 156
applications and identified 53 and 55 bad-credit cases,
respectively. These comparisons demonstrate that threshold
choice changes workload and that the original RF-versus-LR
unequal-cutoff result cannot establish superiority under a
shared review limit.

RF demonstrated a small numerical advantage
under the exact review-capacity constraint,
but the available evidence does not establish
that this advantage is systematic or generalizable.

\subsection{Probability Calibration}
\label{subsec:probability_calibration}

Probability calibration was evaluated for each German credit-risk model using three alternative probability representations: raw predicted probabilities, logistic sigmoid calibration (Platt scaling), and isotonic regression. The calibration procedures were designed to avoid information leakage between model development, calibration, threshold selection, and final test evaluation.

Platt scaling used an unpenalized logistic fit to out-of-fold scores (formally, $C=\infty$), with tolerance $10^{-10}$ and a maximum of 2,000 iterations. Isotonic regression clipped out-of-range inputs. The final calibration mappings were estimated using five-fold out-of-fold (OOF) prediction scores generated from the 800 development observations. Specifically, each observation received a prediction from a model that had not been trained on that observation, and these OOF predictions were subsequently used to estimate the corresponding calibration mapping. For cost-sensitive threshold selection, an additional nested procedure was employed. Within each outer development fold, the calibration mapping was estimated exclusively from three-fold OOF predictions generated within the corresponding outer training subset. The resulting calibration mapping was then applied to the outer validation fold to obtain calibrated predictions for threshold estimation. The test-set labels were not used in fitting the calibration mappings or selecting the decision thresholds and were accessed only during the final evaluation.

Table~\ref{tab:german_calibration} summarizes the calibration performance of Random Forest (RF) and Logistic Regression (LR) on the German credit test cohort. Performance is assessed using the Brier score, expected calibration error (ECE), and calibration intercept and slope. ECE is calculated using 5, 10, and 15 equal-width probability bins to examine the sensitivity of the calibration assessment to binning resolution. The calibration intercept and slope are jointly estimated through logistic regression of the observed outcomes against the logit-transformed predicted probabilities. Ideally, the calibration intercept is zero and the calibration slope is one.

\begin{table}[htbp]
\centering
\caption{Probability calibration performance on the German credit test cohort.}
\label{tab:german_calibration}
\small
\begin{adjustbox}{max width=\linewidth}
\begin{tabular}{llccccc}
\hline
Model & Map & Brier & ECE (5) & ECE (10) & ECE (15) & Intercept / Slope \\
\hline
RF & Raw      & 0.170 & 0.037 & 0.059 & 0.109 & 0.175 / 1.312 \\
RF & Platt    & 0.167 & 0.031 & 0.067 & 0.090 & $-0.055$ / 0.955 \\
RF & Isotonic & 0.178 & 0.069 & 0.075 & 0.081 & $-0.168$ / 0.744 \\
\hline
LR & Raw      & 0.174 & 0.050 & 0.098 & 0.094 & $-0.231$ / 0.651 \\
LR & Platt    & 0.171 & 0.023 & 0.058 & 0.065 & 0.022 / 0.993 \\
LR & Isotonic & 0.171 & 0.027 & 0.074 & 0.075 & $-0.300$ / 0.587 \\
\hline
\end{tabular}
\end{adjustbox}
\end{table}

\begin{figure}[htbp]
    \centering
    \includegraphicsorplaceholder[width=\linewidth]{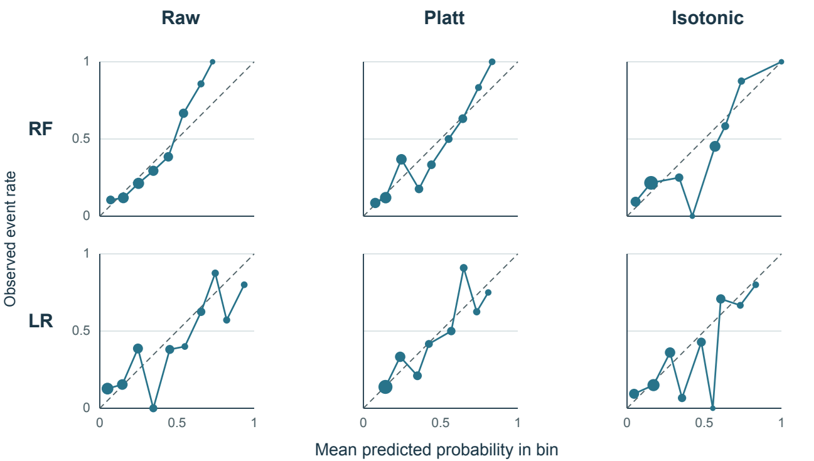}{2.4in}
    \caption{Reliability diagrams for Random Forest (RF) and Logistic Regression (LR) under raw, Platt-scaled, and isotonic probability calibration on the German credit test cohort. Larger markers indicate bins with more observations; marker radius was set to $1.2+0.26\sqrt{n}$, so marker area is not exactly proportional to bin size. The dashed diagonal indicates perfect calibration. Extreme isotonic predictions were clipped to $[10^{-6}, 1-10^{-6}]$ exclusively for calibration intercept and slope estimation.}
    \label{fig:german_calibration}
\end{figure}

Figure~\ref{fig:german_calibration} presents the corresponding reliability diagrams for the German credit test cohort. Each marker represents a nonempty probability bin. Larger markers indicate bins with more observations; marker radius was set to $1.2+0.26\sqrt{n}$, so marker area is not exactly proportional to bin size. The dashed diagonal represents perfect agreement between predicted probabilities and observed event frequencies. For the calibration regression only, extreme isotonic predictions were clipped to the interval $[10^{-6}, 1-10^{-6}]$ before applying the logit transformation to avoid numerical instability.

The results indicate that Platt scaling improved the overall probabilistic performance of both models, although the magnitude and consistency of improvement differed across calibration metrics. For RF, Platt scaling reduced the Brier score from 0.170 to 0.167 and moved the calibration slope from 1.312 to 0.955, bringing it substantially closer to the ideal value of one. Similarly, for LR, the Brier score decreased from 0.174 to 0.171, while the calibration slope improved from 0.651 to 0.993. The corresponding calibration intercepts also moved closer to zero for both models, indicating improved agreement with the ideal calibration relationship.

However, improvements in global calibration measures did not translate uniformly into lower ECE across all binning configurations. In particular, the RF ECE increased from 0.059 to 0.067 when evaluated using 10 equal-width bins, despite the improvement in its Brier score and calibration slope. Across the three binning configurations, the raw RF ECE ranged from 0.037 to 0.109, illustrating the sensitivity of ECE estimates to the selected binning resolution. Isotonic regression did not provide a consistent improvement over the raw probabilities or Platt scaling in terms of Brier score and calibration slope. For LR, the Platt and isotonic Brier scores were both 0.171 when rounded to three decimal places, but isotonic regression produced a substantially less favorable calibration slope.

These findings suggest that Platt scaling provides the more consistent calibration adjustment for the two models in this experiment. Nevertheless, the calibration estimates should be interpreted cautiously. The test cohort contains only 60 bad-credit observations, limiting the precision of bin-level reliability estimates and making ECE particularly sensitive to the distribution of observations across bins. Furthermore, because bad-credit cases were deliberately oversampled in the experimental cohort, the observed calibration characteristics reflect the sampled class distribution rather than necessarily representing the probability calibration expected under the natural prevalence of bad credit in an operational lending population.

\subsection{How Calibration Influences Review Decisions}
\label{subsec:calibration_review_decisions}

Probability calibration can affect threshold-based referral
decisions differently from fixed-capacity screening.
Although strictly increasing calibration transformations
preserve the relative ordering of predicted scores,
isotonic regression may introduce tied probabilities
and thereby affect the ordering of applications near
the review boundary. For calibrated exact-capacity
screening, ties were resolved first using the original
model scores and then, if necessary, by source-row ID.
Under this tie-breaking procedure, calibration did
not change the composition of either model's top-40
review queue. All three Random Forest (RF) score
versions identified 28 adverse cases, whereas all
three Logistic Regression (LR) versions identified
27.

Table~\ref{tab:calibration_threshold_results} presents
the held-out results obtained using cost-minimizing
probability thresholds selected on the development
data. The same threshold-selection procedure was
applied to both classifiers, while the resulting
test-set referral volumes were allowed to vary.
Thus, this analysis evaluates the effect of calibration
on threshold-based decisions rather than performance
under a fixed review capacity.

\begin{table}[htbp]
\centering
\caption{Held-out screening outcomes using
development-selected cost-minimizing thresholds
for raw and calibrated model scores. Referral
volumes are not constrained to a fixed review quota.}
\label{tab:calibration_threshold_results}
\small
\setlength{\tabcolsep}{6pt}
\renewcommand{\arraystretch}{1.15}
\begin{adjustbox}{max width=\linewidth}
\begin{tabular}{llrrrrrr}
\hline
\textbf{Model} &
\textbf{Map} &
\textbf{Cutoff} &
\textbf{Flagged} &
\textbf{TP} &
\textbf{FP} &
\textbf{FN} &
\textbf{Cost/case} \\
\hline
RF & Raw      & 0.210 & 134 & 53 & 81  & 7  & 0.580 \\
RF & Platt    & 0.165 & 126 & 53 & 73  & 7  & 0.540 \\
RF & Isotonic & 0.220 &  80 & 38 & 42  & 22 & 0.760 \\
\hline
LR & Raw      & 0.075 & 156 & 55 & 101 & 5  & 0.630 \\
LR & Platt    & 0.180 & 115 & 48 & 67  & 12 & 0.635 \\
LR & Isotonic & 0.145 & 156 & 55 & 101 & 5  & 0.630 \\
\hline
\end{tabular}
\end{adjustbox}
\begin{flushleft}
\footnotesize
RF: Random Forest; LR: Logistic Regression;
TP: true positives; FP: false positives;
FN: false negatives.
\end{flushleft}
\end{table}

For Random Forest, Platt scaling retained the
identification of 53 adverse cases while reducing
false referrals from 81 to 73. The corresponding
referral volume decreased from 134 to 126
applications, and the observed cost per case
declined from 0.580 to 0.540. In contrast,
isotonic calibration substantially reduced the
number of referrals to 80 but identified only
38 adverse cases, leaving 22 adverse cases
undetected. Its resulting cost per case increased
to 0.760. These findings illustrate that calibration
can materially alter threshold-based screening
outcomes, even when the underlying model's ranking
is largely preserved. In particular, a reduction
in referral volume does not necessarily indicate
improved screening efficiency if it is accompanied
by a substantial increase in missed adverse cases.

The Logistic Regression results show a different
pattern. Under the development-selected
cost-minimizing threshold, the raw model used
a cutoff of 0.075, referred 156 applications,
identified 55 adverse cases, and incurred a cost
per case of 0.630. Platt scaling increased the
cutoff to 0.180 and reduced the referral volume
to 115 applications, but it also reduced the
number of identified adverse cases from 55 to 48.
The resulting cost per case increased slightly
to 0.635. Isotonic calibration produced the same
reported referral volume, true-positive count,
false-positive count, false-negative count, and
cost as the raw model, despite using a different
numerical cutoff of 0.145.

The raw Logistic Regression result also provides
an important comparison with the reference
configuration, which used a probability cutoff
of 0.500 and produced a reported cost per case
of 0.895. Applying the development-based
cost-minimization procedure to the raw Logistic
Regression scores instead selected a cutoff of
0.075, resulting in a cost per case of 0.630.
This difference demonstrates that the choice
of decision threshold can substantially influence
observed screening outcomes, independently of
changes to the underlying classifier. Accordingly,
comparisons between models should distinguish
differences attributable to predictive scores
from those arising from threshold-selection
procedures.

Importantly, none of the six cost-optimized
configurations satisfied the 40-application
review capacity. Their referral volumes ranged
from 80 to 156 applications, substantially
exceeding the available review budget. Therefore,
these results should not be interpreted as
evidence of performance under a fixed-capacity
screening policy. Rather, they demonstrate how
calibration and development-based cost optimization
jointly influence probability-threshold decisions
when referral volumes are allowed to vary.

Finally, the reported test-set outcomes are used
exclusively for evaluating the development-selected
calibration and threshold configurations. They
should not be used retrospectively to select
the preferred calibration method or optimize
its threshold for the same test sample. Such
selection would introduce test-set information
into the model-development process and compromise
the independence of the final evaluation.

\section{Discussion}\label{sec:discussion}
This section interprets the findings in relation to review capacity, statistical uncertainty, probability calibration, and the limits of retrospective credit datasets. Because no actual review interventions or realized losses are observed, event capture is treated as a screening proxy rather than a measure of financial benefit.

\subsection{Capacity and Training-Sample Sensitivity}
The relative screening performance of Random Forest (RF) and Logistic Regression (LR) varied slightly across review capacities. At 10 review slots (5\% capacity), RF identified nine bad-credit cases, compared with seven for LR. At 20 slots (10\% capacity), both models identified 15 bad-credit cases. At 60 slots (30\% capacity), LR identified one additional bad-credit case (35 versus 34). At the remaining capacities, RF identified one more bad-credit case than LR. Although these results show small differences in the number of adverse cases identified, none of the comparisons was statistically significant after correcting for multiple comparisons using the Holm procedure. All five Holm-adjusted exact-test $p$-values were 1.000.

Table~\ref{tab:capacity_sensitivity} reports the number of bad-credit cases identified by each model at each review capacity, the number of applications shared by the two review queues, and both the unadjusted and Holm-adjusted exact-test $p$-values. The unadjusted $p$-value at 5\% capacity was 0.429; it became 1.000 after Holm adjustment. The unadjusted values at the other four capacities were already 1.000.

\begin{table}[htbp]
\centering
\caption{Number of bad-credit cases identified among the highest-scoring applications at different review capacities. Both unadjusted and Holm-adjusted exact-test $p$-values are reported.}
\label{tab:capacity_sensitivity}
\small
\setlength{\tabcolsep}{6pt}
\renewcommand{\arraystretch}{1.15}
\begin{adjustbox}{max width=\linewidth}
\begin{tabular}{crrrrrr}
\hline
\textbf{Capacity} &
\textbf{Slots} &
\textbf{RF TP} &
\textbf{LR TP} &
\textbf{Shared slots} &
\textbf{Exact $p$} &
\textbf{Holm $p$} \\
\hline
5\%  & 10 & 9  & 7  & 6  & 0.429 & 1.000 \\
10\% & 20 & 15 & 15 & 14 & 1.000 & 1.000 \\
20\% & 40 & 28 & 27 & 31 & 1.000 & 1.000 \\
30\% & 60 & 34 & 35 & 44 & 1.000 & 1.000 \\
40\% & 80 & 38 & 37 & 65 & 1.000 & 1.000 \\
\hline
\end{tabular}
\end{adjustbox}
\begin{flushleft}
\footnotesize
RF: random forest; LR: logistic regression;
TP: true positives. Exact $p$ denotes the
unadjusted $p$-value from a two-sided Fisher's
exact test comparing bad and good credit counts
in the RF-only and LR-only groups. Holm $p$
denotes the $p$-value adjusted using the Holm
procedure across the five German review-capacity
comparisons.
\end{flushleft}
\end{table}

\begin{figure}[htbp]
    \centering
    \includegraphicsorplaceholder[width=0.90\linewidth]{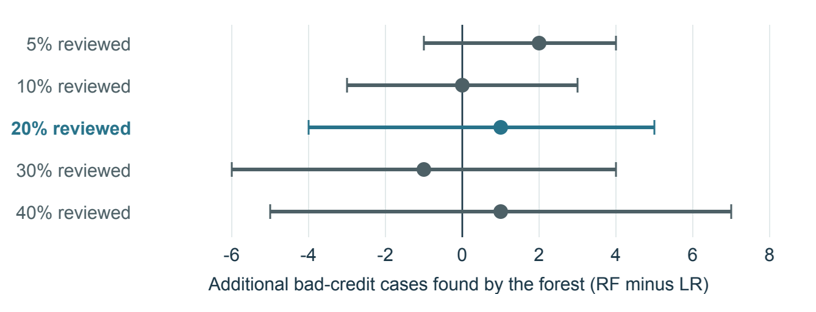}{2.1in}
    \caption{Difference in the number of bad-credit cases identified by Random Forest and Logistic Regression across review capacities, with pointwise 95\% paired bootstrap confidence intervals. Differences are calculated as Random Forest minus Logistic Regression; positive values favor Random Forest, while negative values favor Logistic Regression. The blue row marks the primary 20\% review-capacity scenario.}
    \label{fig:capacity_sensitivity}
\end{figure}

Figure~\ref{fig:capacity_sensitivity} shows the difference in the number of bad-credit cases identified by RF and LR across the five review capacities. The difference is defined as the number identified by RF minus the number identified by LR. Thus, positive values favor RF, whereas negative values favor LR. The pointwise 95\% paired bootstrap confidence intervals cross zero at every capacity, indicating that the observed differences are not distinguishable from zero within these intervals. The blue row marks the 20\% review capacity (40 applications).

To assess the sensitivity of the results to the composition of the training data, both models were refitted using each of 300 bootstrap samples drawn from the development dataset, while the same 200 held-out test observations were retained for evaluation. At the primary capacity of 40 review slots, RF identified more bad-credit cases in 152 bootstrap fits, the models identified the same number in 49 fits, and LR identified more in 99 fits. The median difference, calculated as RF minus LR, was one additional bad-credit case in favor of RF. The empirical inverse-CDF 2.5th and 97.5th percentiles of the 300 training-bootstrap differences were $-4$ and $+5$, respectively. These endpoints are based on the ordered empirical draws rather than linear interpolation between adjacent order statistics, and indicate substantial variation around this small median difference. These results suggest that the observed advantage of RF at the primary review capacity was sensitive to the training sample. The frequencies of wins, ties, and losses describe variation across the 300 bootstrap training samples and should not be interpreted as probabilities of model superiority in a new lending population.

As an additional assessment of training-sample sensitivity, out-of-bag performance was evaluated using development observations excluded from each bootstrap sample. Across the 300 bootstrap fits, RF achieved a mean out-of-bag ROC AUC of 0.780 and a mean average precision of 0.598. LR achieved corresponding mean values of 0.770 and 0.589, respectively. All 300 RF out-of-bag ROC AUC and average-precision values matched the archived results. This agreement provides a consistency check on the reported RF out-of-bag evaluation.

\subsection{Resampling and Verification}
Eight class-resampling methods were evaluated using the same five stratified folds, with resampling applied exclusively to the training partition within each fold. The original Logistic Regression (LR) model specification was retained across all resampling experiments to isolate the effects of the sampling strategies. The sampling procedures were independently implemented, and their fold-level average precision (AP) and ROC AUC results were compared against the corresponding outputs from the original \texttt{imbalanced-learn} implementations. All 40 method–fold pairs matched on both metrics.

In addition to mean fold-level AP, Table~\ref{tab:resampling_results} reports the number of bad-credit cases identified among the 160 highest-scoring applications obtained by pooling the 800 out-of-fold predictions. This provides a capacity-oriented assessment of the development results, using a review quota equivalent to 20\% of the pooled out-of-fold observations.

\begin{table}[htbp]
\centering
\caption{Development-stage performance of the baseline models and eight class-resampling methods. Mean average precision (AP) is calculated across five stratified folds. Bad cases in 160 slots denotes the number of bad-credit cases among the 160 highest-scoring pooled out-of-fold predictions.}
\label{tab:resampling_results}
\small
\setlength{\tabcolsep}{6pt}
\renewcommand{\arraystretch}{1.15}
\begin{adjustbox}{max width=\linewidth}
\begin{tabular}{lrr}
\hline
\textbf{Development pipeline} &
\textbf{Mean AP} &
\textbf{Bad cases in 160 slots} \\
\hline
Random Forest, no resampling        & 0.634 & 100 \\
Logistic Regression, no resampling  & 0.602 & 98  \\
Random oversampling                 & 0.602 & 100 \\
Random undersampling                & 0.595 & 101 \\
SMOTE                               & 0.600 & 99  \\
ADASYN                              & 0.604 & 100 \\
Tomek links                         & 0.593 & 96  \\
SMOTE with edited nearest neighbors & 0.611 & 103 \\
SMOTE with Tomek links              & 0.605 & 99  \\
SMOTE for mixed features (SMOTENC)  & 0.613 & 101 \\
\hline
\end{tabular}
\end{adjustbox}
\end{table}

Among the eight resampling approaches, SMOTENC achieved the highest mean AP (0.613), whereas SMOTE combined with edited nearest neighbors produced the highest top-160 yield, identifying 103 bad-credit cases. These results illustrate that the resampling method with the highest mean average precision does not necessarily produce the highest pooled out-of-fold event count at a specified review quota. Because these are development-stage results, they are exploratory and are not evidence of superior held-out performance. The resampling experiments were exploratory and were conducted using the development data. Selecting either of these variants to replace a primary model on the basis of these results would require evaluation on a separate, independent cohort to avoid introducing selection bias into the held-out test evaluation.

On the 200 held-out observations, RF achieved a ROC AUC of 0.767 and an AP of 0.636, compared with 0.753 and 0.597, respectively, for LR. The December verification rerun, conducted by the study team from the archived input files, reproduced the ordering of all 200 German test observations. At stored precision, the RF scores matched the original predictions; the largest absolute difference in LR scores was no greater than $3.103 \times 10^{-7}$. The RF cutoff reproduced all 200 original binary decisions. These checks constitute computational verification within the study team, supported by separate verification code; they are not a third-party replication.

Replaying the historical inference code on the archived scores reproduced percentile and bias-corrected and accelerated (BCa) limits for ten measures using 5,000 draws. In 3,000 paired draws, the average-precision difference was 0.0393, with a 95\% interval of $[-0.0325,0.1030]$. The November exploratory analyses---the twelve-pipeline search, feature-selection and imputation studies, and leave-one-out run---remain available as archived outputs and were not rerun as part of the December verification. The manuscript and public package distinguish these historical analyses from the analyses rerun in December.

Finally, the original McNemar test compared the models' overall classification correctness under their respective decision thresholds. Because the resulting workloads were unequal, this test does not provide a direct comparison of the models under an identical review-capacity constraint. Its result should therefore be interpreted as a comparison of paired classification correctness under the original threshold-based decisions, rather than as evidence of superiority in capacity-constrained screening.

\subsection{Verification of the Training and Decision Rules}
The implemented modeling procedure computes logarithmic transformations and prespecified indicators for each observation before data splitting. Because these operations depend exclusively on the corresponding observation, they do not introduce information leakage across data partitions. Imputation, feature scaling, categorical encoding, and feature selection are fitted exclusively within each training partition. The implementation passes only the training observations and their corresponding labels to the fitting procedure and subsequently applies \texttt{predict\_proba} to the disjoint validation partition. The primary random forest and logistic regression models use identical feature sets and are evaluated without resampling.

\subsubsection{Target Encoding and Synthetic Examples}
Target encoding is evaluated separately as a sensitivity experiment using logistic regression. During pipeline fitting, the categorical transformer invokes \texttt{TargetEncoder.fit\_transform} with three internal stratified folds. Consequently, each training observation receives an encoding estimated from the other internal folds, whereas validation observations are encoded using the mapping learned from the complete outer training partition, consistent with the cross-fitting behavior documented in scikit-learn \cite{scikitTargetEncoder}. Repeating the procedure across all five outer folds reproduced the five archived average-precision scores to numerical precision.

All eight resampling variants are applied exclusively to the training observations. The validation observations retain their original sample size and class distribution when model predictions are generated. Nevertheless, synthetic interpolation in a one-hot encoded feature space can produce fractional indicator values or combinations that do not correspond to valid categorical observations. Agreement with the archived fold-level metrics therefore verifies the computational implementation but does not eliminate this underlying limitation of synthetic interpolation.

\subsubsection{The \texorpdfstring{$0.210$}{0.210} Cutoff and Bootstrap Scope}
Applying the prespecified tie-breaking rules to the development cost grid recovered the decision cutoff of $0.210$. Applying the stored full-precision cutoff to the refitted random forest reproduced all 200 archived binary decisions, including 53 true positives and 81 false positives. The cost-based experiment and the fixed-quota experiment deliberately employ different decision rules and therefore address distinct evaluation objectives.

Resampling paired test observations and reranking both model queues quantifies uncertainty conditional on the fitted models and the observed test-set class distribution. In contrast, refitting both models on bootstrap samples drawn from the development data assesses sensitivity to variation in the training observations. Neither procedure repeats the candidate-model selection process. The following experiment addresses this limitation by incorporating model-family selection, hyperparameter optimization, and cost-cutoff selection directly into the validation procedure.

\subsection{Repeated Nested Validation}
The model-selection procedure was evaluated using only the original 800 development observations. Three repetitions of stratified five-fold outer cross-validation were conducted using random seeds 199, 299, and 399. In each repetition, the outer training partition contained 640 observations, while the remaining 160 observations were reserved for outer evaluation. Within each outer training partition, three-fold stratified cross-validation was used for model selection. Thus, each observation appeared exactly once in an outer evaluation fold per repetition.

Four candidate configurations without resampling were evaluated using the established preprocessing procedure. These comprised two random forest configurations with minimum leaf sizes of 3 and 5, and two logistic regression configurations with regularization parameters $C \in \{0.1, 1\}$. Within each inner cross-validation procedure, the candidate configurations were evaluated using pooled out-of-fold average precision. The configuration achieving the highest average precision was selected separately within each model family and across all four candidates. Each selected model was subsequently refitted using the complete outer training partition of 640 observations. The verification rerun refitted all four candidates in each outer training set; all 45 family-level and joint-selection results agreed across the 15 outer folds. The joint rule selected LR with $C=0.1$ nine times, RF with leaf size 3 five times, and RF with leaf size 5 once. Because outer training sets overlap and observations recur across repetitions, these 15 fold results are dependent and are not independent replications.

For cost-based evaluation, the decision threshold was independently selected using the inner out-of-fold predictions by minimizing a prespecified asymmetric loss function with a 5:1 penalty ratio for false negatives relative to false positives. Ties were resolved by selecting the threshold with the highest F1-score, followed by the threshold closest to 0.5, and finally the smaller cutoff. Separately, a fixed review capacity of 32 observations per model was imposed in each outer evaluation fold, allowing the models to be compared under an identical review workload.

\begin{table}[htbp]
\centering
\caption{Repeated nested validation results across three stratified repetitions.}
\label{tab:repeated_nested_validation}

\small
\setlength{\tabcolsep}{5pt}
\renewcommand{\arraystretch}{1.15}

\resizebox{\linewidth}{!}{%
\begin{tabular}{lccccc}
\hline
\textbf{Selection rule}
& \textbf{Adverse cases found}
& \textbf{Mean outer AP}
& \textbf{Quota cost}
& \textbf{Tuned cutoff cost} \\
& \textbf{(R1/R2/R3)}
& & & \\
\hline
Best forest
& 103 / 103 / 105
& 0.624
& 0.923
& 0.567 \\

Best logistic
& 102 / 102 / 100
& 0.618
& 0.940
& 0.522 \\

Best of four
& 103 / 102 / 107
& 0.621
& 0.920
& 0.554 \\
\hline
\end{tabular}%
}
\end{table}

The inner selection procedure selected logistic regression with $C=0.1$ in nine outer folds and a random forest configuration in the remaining six. The optimized numerical decision thresholds ranged from 0.090 to 0.290 across the family-specific and joint selection procedures.

Under the fixed review quota, the tuned random forest identified one, one, and five additional adverse cases relative to logistic regression across the three respective repetitions. In contrast, when evaluated using independently optimized numerical decision thresholds, logistic regression achieved a lower average cost. These findings reflect different operational objectives: maximizing the identification of adverse cases under a constrained review capacity versus minimizing the prespecified cost function using independently optimized decision thresholds.

The outer cross-validation folds reuse observations across repetitions and have overlapping training partitions. Consequently, the three repetition-level totals characterize the variability of the model-selection procedure rather than representing three statistically independent cohorts. Furthermore, this nested validation experiment evaluates the two model families and four candidate configurations considered in the revised experimental design. It does not reproduce the broader search across all twelve historically evaluated pipelines, nor does it establish external validity on data from a new lending institution.

\subsection{Evaluation on Three Additional Public Datasets}\label{subsec:additional_datasets}
To assess the portability of the proposed review procedure, we
independently refitted both model families on three additional
publicly available UCI datasets. For each dataset, we employed a
stratified 80/20 train--test split with random seed 42, followed by
five-fold cross-validation on the development partition. The random
forest and logistic regression models retained the same configurations
used in the German credit benchmark. The review capacity was set to
$\lfloor 0.20 \times n_{\mathrm{test}} \rfloor$, ensuring that both
models were evaluated under an identical review workload within each
dataset. Importantly, model parameters were estimated independently
for each cohort; no German model coefficients were transferred, and
outcomes were not pooled across countries. This design provides a
comparative assessment of procedural portability while preserving
the distinct characteristics of each dataset.

\subsubsection{Approval Decisions in Australia and Japan}
The Australian Statlog dataset contains 690 anonymized credit
applications. We defined the 383 observations assigned to coded
class 0 as the target event, consistent with the documented class
distribution. The feature set comprised six numerical and eight
categorical variables, retaining the original source coding.
The released file contains no explicit missing entries. Its
accompanying documentation reports that 37 records had one or
more missing values before distribution and that continuous
attributes were mean-imputed while categorical attributes were
mode-imputed. Because the original missing-cell mask and the
samples used to calculate those replacement values are unavailable,
these substitutions could not be reconstructed within training
folds. Furthermore, the anonymized records do
not support conclusions about subsequent repayment behavior or the
influence of protected demographic characteristics
\cite{quinlan1987}.

For Japan, we selected Sano's 125-record \texttt{credit.lisp}
dataset, which explicitly distinguishes between granted and declined
credit applications. This source was preferred over the 690-record
\texttt{crx} dataset distributed through the same Japanese archive
to avoid potential duplication of the Australian benchmark.
Historical credit refusal was defined as the target event. Six input
variables were retained, representing employment, purchased item,
deposit, monthly payment, repayment term, and tenure. Personal
identifiers and demographic variables, including age, sex, marital
status, and region, were excluded. We also excluded expert decision
rules to ensure that the models were evaluated using applicant-level
input features rather than pre-existing decision logic. The tenure predicate was asserted for 124 of the 125 subjects;
subject s15 had no tenure fact. We treated this absent fact as
missing, retained explicit zero values, and estimated the median
within each training fold
\cite{sano1992}.

\subsection{Taiwan Dataset Characteristics and Review-Budget Sensitivity}
The Taiwan dataset comprises 30,000 existing credit-card accounts, including 6,636 instances of next-month payment default. Both model families used credit limit, education, repayment status, billing amounts, and historical payment amounts as predictors. Education and the six repayment-status variables were one-hot encoded, whereas numerical variables were standardized. Account identifiers and demographic attributes, including age, sex, and marital status, were excluded from model fitting.

The four datasets differ in the nature of their outcome labels. The German data record repayment outcomes on granted loans, whereas the Australian and Japanese labels reflect historical credit decisions. In contrast, the Taiwan dataset records next-month payment default on existing credit-card accounts \cite{yeh2009}. These differences are important when interpreting predictive performance, review-queue composition, and potential operational implications across the four cohorts. In particular, predicting historical credit decisions is not equivalent to identifying subsequent defaults. Consequently, the results should be interpreted within the specific outcome definition and decision context of each dataset.

\subsubsection{Data Sources, Licensing, and Provenance}
All four datasets are distributed under the Creative Commons Attribution 4.0 International (CC BY 4.0) license. To support data transparency and reproducibility, the accompanying reproducibility package identifies the original data contributors, provides links to the publicly available data sources, documents the mirrors used to obtain the three additional datasets, and records the corresponding input-file hashes and target-label transformations. These records facilitate verification of data provenance, identification of the exact input files used in the experiments, and replication of the preprocessing and evaluation procedures. The licensing information and source documentation also provide a basis for appropriate attribution and responsible reuse of the datasets.

\subsubsection{Sensitivity to Review Capacity}
An important operational question is whether the observed improvement in Taiwan would persist if the review team had substantially less capacity. To investigate this question, we evaluated the five review budgets used in the German analysis on the same 6,000 Taiwanese test accounts, including 1,327 next-month defaults. The fitted models and their predicted scores were held fixed throughout the comparison. This exploratory analysis uses the original 20\% review-budget result as a reference and examines how the relative performance of Random Forest (RF) and Logistic Regression (LR) changes as the available review capacity varies.

\begin{table}[htbp]
\centering
\caption{Defaults captured by Random Forest and Logistic Regression across review budgets in the Taiwan test cohort. Shared counts represent accounts selected by both models. Differences and 95\% bootstrap intervals are calculated as RF minus LR.}
\label{tab:taiwan_budget_sensitivity}
\small
\setlength{\tabcolsep}{5pt}
\renewcommand{\arraystretch}{1.15}
\begin{adjustbox}{max width=\linewidth}
\begin{tabular}{lrrrrrr}
\hline
\textbf{Budget} &
\textbf{Reviews} &
\textbf{Shared} &
\textbf{RF} &
\textbf{LR} &
\textbf{Difference} &
\textbf{95\% Interval} \\
\hline
5\%  & 300   & 205   & 227 & 221 & $+6$  & $[-7,\,19]$ \\
10\% & 600   & 512   & 407 & 408 & $-1$  & $[-13,\,14]$ \\
20\% & 1,200 & 1,057 & 680 & 653 & $+27$ & $[11,\,45]$ \\
30\% & 1,800 & 1,475 & 826 & 796 & $+30$ & $[10,\,51]$ \\
40\% & 2,400 & 1,925 & 927 & 906 & $+21$ & $[-2,\,45]$ \\
\hline
\end{tabular}
\end{adjustbox}
\end{table}

At a review budget of 600 applications (10\%), Random Forest identified 407 defaults, whereas Logistic Regression identified 408. Thus, the models produced nearly identical results, with a slight advantage for Logistic Regression. At 1,200 reviews (20\%), both models selected 1,057 common applicants. Among their exclusive referrals, Random Forest identified 69 additional defaults, compared with 42 identified by Logistic Regression. Consequently, Random Forest captured 27 more defaults overall, corresponding to an incremental yield of 2.25 additional defaults per 100 reviews.

The largest observed difference occurred at the 30\% review budget, where Random Forest identified 30 additional defaults. However, this advantage decreased to 21 defaults at the 40\% budget, and the corresponding bootstrap interval included zero. At the 5\% budget, the observed advantage was six defaults, but its interval also included zero. These findings indicate that the relative advantage of Random Forest is not constant across workload levels. Instead, it varies with the number of applications available for review. From an operational perspective, this reinforces the importance of evaluating competing models at review capacities that reflect actual institutional constraints. Selecting a deployment budget solely because it produces the largest observed performance difference would require independent confirmation using a previously unevaluated cohort.

\subsubsection{Uncertainty Across Review Budgets}
To quantify uncertainty in the differences between the two models, we performed 2,000 paired bootstrap replications, sampling with replacement within the two outcome classes using random seed 6021. Each bootstrap replication retained the paired RF and LR scores for every sampled account and independently reconstructed both review queues at all five budget levels. The resulting 95\% percentile intervals were obtained from the 2.5th and 97.5th percentiles of the empirical distribution of paired differences in defaults captured. The estimate at the 20\% review budget reproduces the corresponding result reported in Table \ref{tab:paired_cohort_comparison}.

Because the review queues are nested as the available capacity increases and both models are evaluated on the same sampled applicants, the bootstrap procedure preserves the paired structure of the model comparisons across review budgets. Nevertheless, the reported intervals characterize uncertainty at individual budget levels and should not be interpreted as providing simultaneous 95\% coverage across all five comparisons. In particular, the multiple budget-specific comparisons do not account for a family-wise error guarantee, and the intervals should therefore be interpreted as pointwise uncertainty estimates.

\subsection{Results Across Cohorts} \label{sec:results_across_cohorts}
Table~\ref{tab:cross_cohort_results} summarizes the held-out review
outcomes for both model families across the four cohorts. Each model
was evaluated at the same review capacity within its respective
dataset. The event definition is cohort-specific, as described in
Section~\ref{subsec:additional_datasets}. The cost metric assigns five units to each missed event
and one unit to each false referral, representing a hypothetical
asymmetric-cost scenario rather than an estimate of realized
financial losses.

\begin{table}[!htbp]
\centering
\caption{Held-out review outcomes across four cohorts at equal
workload within each dataset.}
\label{tab:cross_cohort_results}
\small
\setlength{\tabcolsep}{5pt}
\renewcommand{\arraystretch}{1.15}

\begin{threeparttable}
\begin{tabularx}{\linewidth}{
@{}l l r r r r r r@{}
}
\toprule
\textbf{Cohort} &
\textbf{Model} &
\textbf{Slots} &
\textbf{Found/Events} &
\textbf{Recall} &
\textbf{Precision} &
\textbf{FPR} &
\textbf{Cost} \\
\midrule
Germany   & RF & 40   & 28/60    & 46.7\% & 70.0\%  & 8.6\%  & 0.860 \\
Germany   & LR & 40   & 27/60    & 45.0\% & 67.5\%  & 9.3\%  & 0.890 \\
\addlinespace
Australia & RF & 27   & 27/77    & 35.1\% & 100.0\% & 0.0\%  & 1.812 \\
Australia & LR & 27   & 25/77    & 32.5\% & 92.6\%  & 3.3\%  & 1.899 \\
\addlinespace
Japan     & RF & 5    & 1/8      & 12.5\% & 20.0\%  & 23.5\% & 1.560 \\
Japan     & LR & 5    & 3/8      & 37.5\% & 60.0\%  & 11.8\% & 1.080 \\
\addlinespace
Taiwan    & RF & 1200 & 680/1327 & 51.2\% & 56.7\%  & 11.1\% & 0.626 \\
Taiwan    & LR & 1200 & 653/1327 & 49.2\% & 54.4\%  & 11.7\% & 0.653 \\
\bottomrule
\end{tabularx}

\begin{tablenotes}[flushleft]
\footnotesize
\item \textit{Abbreviations:} RF, random forest; LR, logistic
regression; FPR, false-positive rate. Found/Events denotes the
number of target events identified within the review quota divided
by the total number of target events in the held-out test set.
\end{tablenotes}
\end{threeparttable}
\end{table}

The results indicate that the relative performance of the two model
families varies across cohorts. In Taiwan, the random forest
identified 680 of the 1,327 default events within the 1,200 available
review slots, compared with 653 identified by logistic regression.
This corresponds to 27 additional detected defaults, or 2.25
additional events per 100 reviews, on the evaluated test split.
However, this difference represents an improvement in event
identification under the specified review quota and should not be
interpreted as a direct estimate of losses prevented through human
intervention.

In Australia, the random forest identified two more coded negative-
class decisions than logistic regression, while maintaining 100\%
precision and a zero false-positive rate on the evaluated split.
In contrast, logistic regression performed better in Japan,
identifying three declined applications compared with one identified
by the random forest. The Japanese results warrant particular
caution because the review quota was only five applications. At
this capacity, a single additional or missed event changes precision
by 20 percentage points, making the observed estimates highly
sensitive to individual cases.

\subsection{Paired Statistical Comparison Across Cohorts}
To quantify the difference in review outcomes between the two model
families, we calculated the difference in the number of target
events identified by the random forest and logistic regression under
identical review capacities. Table~\ref{tab:paired_cohort_comparison}
reports these differences, together with case-stratified
paired-bootstrap confidence intervals and McNemar test results.

The paired bootstrap independently resampled test cases and
reranked both model-generated review queues for each resample.
We conducted 10,000 bootstrap iterations for Germany and 2,000
iterations for each of the three additional cohorts. The two-sided exact McNemar test used only discordant captures
among actual target events. The RF-only and LR-only discordant
counts were 4 and 3 in Germany, 11 and 9 in Australia, 0 and 2
in Japan, and 69 and 42 in Taiwan. The four raw McNemar values
were adjusted together using Holm's procedure. The reported
confidence intervals are unadjusted and pointwise rather than
simultaneous across cohorts.

\begin{table}[!htbp]
\centering
\caption{Matched-workload comparison of target events captured by
Random Forest and Logistic Regression across the four cohorts.}
\label{tab:paired_cohort_comparison}
\small
\setlength{\tabcolsep}{4pt}
\renewcommand{\arraystretch}{1.2}
\begin{adjustbox}{max width=\linewidth}
\begin{tabular}{lrrrrrrr}
\toprule
\textbf{Cohort} & \textbf{Slots} & \textbf{RF} & \textbf{LR} &
\textbf{$\Delta$} & \textbf{95\% CI} & \textbf{Exact $p$} &
\textbf{Holm $p$} \\
\midrule
Germany   & 40   & 28  & 27  & $+1$  & $[-4,5]$   & 1.0000 & 1.0000 \\
Australia & 27   & 27  & 25  & $+2$  & $[0,5]$    & 0.8238 & 1.0000 \\
Japan     & 5    & 1   & 3   & $-2$  & $[-4,0]$   & 0.5000 & 1.0000 \\
Taiwan    & 1,200& 680 & 653 & $+27$ & $[11,45]$  & 0.0132 & 0.0529 \\
\bottomrule
\end{tabular}
\end{adjustbox}
\begin{flushleft}
\footnotesize
RF and LR columns report target events captured at the stated
matched review quota. $\Delta$ is RF minus LR. Exact $p$ is the
two-sided exact McNemar test among target-event observations;
Holm $p$ adjusts the four cohort-level tests. Confidence
intervals are unadjusted pointwise paired-bootstrap intervals.
The cohort outcomes are not interchangeable: Germany and Taiwan
measure credit performance, whereas Australia and Japan measure
historical credit decisions.
\end{flushleft}
\end{table}

Taiwan exhibited the largest absolute difference in favor of the
random forest, with 27 additional default events identified under
the same review capacity. The corresponding nominal McNemar test
yielded $p=0.013234$. The 69 RF-only and 42 LR-only
captures among Taiwan's 1,327 defaults generated this paired
test result. After applying the Holm correction across the four
cohort-level McNemar tests, the adjusted $p$-value for Taiwan
was $0.052934$. Thus, the Taiwan result does not
meet the conventional 0.05 significance threshold following
correction for multiple comparisons.

The bootstrap confidence interval for Taiwan remained entirely
positive, whereas the multiplicity-adjusted McNemar result was
marginally above the conventional significance threshold. These
findings should not be interpreted as contradictory because the
bootstrap interval and McNemar test evaluate differences using
distinct statistical procedures and inferential assumptions.

Overall, the cross-cohort findings suggest that the relative
effectiveness of the two model families depends on the underlying
dataset, target definition, and available review capacity. Although
the random forest demonstrated a favorable event-capture difference
in Germany, Australia, and Taiwan, logistic regression performed
better in Japan. The limited Japanese sample and the absence of
consistent statistical evidence across all cohorts preclude a
general claim of random-forest superiority. Independent replication
using temporally separated samples and data from additional
institutions is necessary before establishing whether the observed
differences generalize beyond the evaluated datasets.

\subsection{Subgroup Performance at the Shared Review Quota} \label{subsec:subgroup_performance}
We conducted a descriptive subgroup audit to examine differences in
referral burden and adverse-event detection across the available
demographic and socioeconomic groups. Each subgroup was evaluated
after the corresponding model had filled its single overall review
queue. No subgroup-specific thresholds or independent review quotas
were introduced. Consequently, the reported metrics reflect subgroup
outcomes under a common operational review policy rather than
performance under independently optimized group-level decision
thresholds.

The audit considers three complementary measures: referral rate,
which represents the proportion of subgroup members selected for
review; recall, which measures the proportion of adverse outcomes
captured within the review queue; and false-positive rate (FPR),
which measures the proportion of non-events incorrectly referred.
These measures provide a descriptive assessment of how the shared
review policy distributes review burden and identifies adverse
outcomes across subgroups.

Importantly, excluding explicitly sensitive attributes from model
fitting does not necessarily eliminate group-related information.
Correlated predictors, including employment history, occupation,
and credit limit, may retain information associated with demographic
or socioeconomic characteristics. Therefore, subgroup differences
may persist even when direct demographic identifiers are excluded.

\subsubsection{Descriptive Subgroup Audit}
Table~\ref{tab:subgroup_audit} presents the subgroup-level results
for Germany and Taiwan. For each metric, the first value corresponds
to the random forest (RF), and the second corresponds to logistic
regression (LR). The FPR is calculated using the non-event
observations within each subgroup.

\begin{table}[!htbp]
\centering
\caption{Paired descriptive subgroup audit under the shared review
quota. Values within each metric column are reported as
RF / LR.}
\label{tab:subgroup_audit}
\small
\setlength{\tabcolsep}{4pt}
\renewcommand{\arraystretch}{1.2}

\begin{threeparttable}
\begin{tabularx}{\linewidth}{
@{}l l r r r r r@{}
}
\toprule
\textbf{Cohort} &
\textbf{Group} &
\textbf{$n$} &
\textbf{Events} &
\textbf{Referral (\%)} &
\textbf{Recall (\%)} &
\textbf{FPR (\%)} \\
\midrule

Germany & Age under 30
& 88 & 31
& 20.5 / 25.0
& 48.4 / 51.6
& 5.3 / 10.5 \\

Germany & Age 30+
& 112 & 29
& 19.6 / 16.1
& 44.8 / 37.9
& 10.8 / 8.4 \\

Germany & Foreign worker
& 6 & 1
& 16.7 / 16.7
& 100.0 / 100.0
& 0.0 / 0.0 \\

\addlinespace

Taiwan & Recorded female
& 3598 & 766
& 18.8 / 18.9
& 50.4 / 49.0
& 10.3 / 10.8 \\

Taiwan & Recorded male
& 2402 & 561
& 21.7 / 21.6
& 52.4 / 49.6
& 12.4 / 13.1 \\

Taiwan & Age under 30
& 1912 & 427
& 22.1 / 22.6
& 55.5 / 54.1
& 12.5 / 13.6 \\

Taiwan & Age 30+
& 4088 & 900
& 19.0 / 18.8
& 49.2 / 46.9
& 10.5 / 10.8 \\

\bottomrule
\end{tabularx}

\begin{tablenotes}[flushleft]
\footnotesize
\item \textit{Abbreviations:} RF, random forest; LR, logistic
regression; FPR, false-positive rate. The first and second values
in each rate column correspond to RF and LR, respectively.
Age-based and sex-based subgroup definitions overlap in Taiwan
and should not be interpreted as mutually exclusive partitions.
\end{tablenotes}
\end{threeparttable}
\end{table}

\subsubsection{Interpretation of Subgroup Results}
The German subgroup results require particular caution because of
the limited representation of foreign workers. Only six observations
carried the foreign-worker code, including one adverse credit
outcome. Both models identified this single event within their
respective review queues, resulting in an observed recall of 100\%.
However, the corresponding 95\% Wilson confidence interval ranges
from 20.7\% to 100\%, illustrating the substantial uncertainty
associated with this estimate. Therefore, the observed result does
not establish consistently high detection performance for this
subgroup.

Among German applicants aged 30 and above, the random forest
achieved a recall of 44.8\%, with a reported 95\% Wilson confidence
interval of 28.4\% to 62.5\%. This estimate indicates that fewer
than half of the adverse outcomes in this subgroup were captured
under the shared review quota. The combined personal-status/sex
coding available in the German dataset also prevents reliable
identification and evaluation of standalone sex-based subgroups.
Accordingly, further demographic comparisons cannot be supported
by the available variables.

For Taiwan, the random forest produced false-referral rates of
10.3\% among recorded female accounts and 12.4\% among recorded
male accounts. The corresponding 95\% Wilson confidence intervals
were 9.2\%--11.5\% and 11.0\%--14.0\%, respectively. Logistic
regression yielded slightly higher false-referral rates in both
groups, at 10.8\% for recorded female accounts and 13.1\% for
recorded male accounts. These differences indicate modest
descriptive variation in referral outcomes between the two
recorded sex groups under the evaluated review policy.

Age-based comparisons in Taiwan also reveal differences in
subgroup-level event capture. The random forest achieved a recall
of 55.5\% among accounts associated with individuals younger than
30, compared with 49.2\% among those aged 30 and above. Logistic
regression exhibited the same general pattern, with corresponding
recall rates of 54.1\% and 46.9\%. The observed differences should
be interpreted in the context of subgroup event prevalence,
available review capacity, and the characteristics of the
underlying credit-account population.

The reported confidence intervals are descriptive, within-group
Wilson intervals conditional on the observed review outcomes.
They do not constitute formal tests of equality between groups,
identify causal mechanisms, or establish whether either model
satisfies a particular fairness criterion. In particular, differences
in referral rates, recall, and FPR should not be interpreted
independently of the underlying event distributions and the shared
review-capacity constraint.

Complete subgroup denominators, performance estimates, and
confidence intervals for both model families are provided in the
supplementary material. The small Japanese holdout sample and the
absence of sufficiently informative demographic attributes in the
anonymized Australian dataset further restrict the scope of
cross-cohort subgroup comparisons.

Overall, the subgroup audit demonstrates that a shared review quota
does not necessarily produce uniform referral burdens or adverse-
event detection rates across demographic groups. Although the
observed differences provide useful descriptive evidence, the
available sample sizes, feature limitations, and dataset-specific
target definitions do not support definitive conclusions about
algorithmic fairness or systematic subgroup disadvantage.

\subsection{Implications of a Fixed Review Budget}
Under a fixed review quota, identifying one additional adverse event necessarily replaces one missed event and one false-positive referral with a correctly identified adverse event. For a dataset containing \(N\) applications, the resulting change in mean loss is

\begin{equation}
\Delta L =
-\frac{(c_{\mathrm{FN}}+c_{\mathrm{FP}})\Delta TP}{N},
\label{eq:fixed_quota_loss}
\end{equation}

where \(c_{\mathrm{FN}}\) and \(c_{\mathrm{FP}}\) denote the respective costs of false negatives and false positives, and \(\Delta TP\) represents the change in the number of correctly identified adverse events. Under the assumed 5:1 cost ratio, identifying one additional adverse case in the German test cohort reduces the mean loss by \(6/200=0.030\) normalized units per application. More generally, for any positive and constant error costs, the model ordering remains unchanged at a given review quota because the loss reduction is proportional to the number of additional adverse events identified.

The two German review queues shared 31 applicants, leaving 18 applicants selected exclusively by one of the two models. These nonoverlapping selections are particularly relevant to operational decision-making because they identify the applicants whose review status would change when switching models. Examining the subsequent outcomes of these applicants would provide a more direct assessment of the practical value of model substitution. The change in model preference observed at a 30\% review budget further illustrates that model performance can depend on the available review capacity.

The two decision policies address fundamentally different operational requirements. When an institution has a predetermined review capacity, it can rank applications by predicted risk and select the highest-priority cases until the available quota is exhausted. Conversely, when applications are processed continuously, a numerical probability threshold can determine whether an individual application is referred for review. However, this threshold-based approach does not guarantee a constant workload because the resulting referral volume depends on the distribution of predicted probabilities. Even when thresholds are calibrated to the same development workload, the corresponding test-set referral volumes can differ. Consequently, the distinction between ranking-based and threshold-based policies should be considered explicitly when translating predictive performance into operational decisions.

\subsection{Economic Interpretation}
The assumed 5:1 relative loss ratio prioritizes the identification of adverse credit outcomes, assigning substantially greater importance to avoiding missed adverse cases than to preventing unnecessary referrals. This assumption can favor models that identify additional adverse cases even when doing so requires a larger review workload. Nevertheless, a lender considering a model transition would need to incorporate additional economic factors, including the expected credit exposure, probability of loss recovery, marginal review costs, and potential costs associated with delaying decisions for creditworthy applicants.

Under a fixed review quota and an identical per-case review cost, the total review expenditure remains constant across the competing models. Therefore, the economic implications of switching models depend primarily on the applicants entering or leaving the review queue and the extent to which subsequent intervention can reduce realized credit losses. This distinction emphasizes that improvements in predictive performance do not necessarily translate directly into equivalent financial benefits.

Probability calibration is particularly important when review decisions are triggered by numerical thresholds. Platt scaling reduced the Brier score for both the random forest (RF) and logistic regression (LR) models. However, when the decision thresholds were optimized separately for the calibrated and uncalibrated models, the assumed cost per case decreased from 0.580 to 0.540 for RF but increased slightly from 0.630 to 0.635 for LR. Neither model’s top-40 ranking changed following calibration. Thus, although calibration improved probability estimation for both models, its effect on threshold-based decision performance differed. These findings demonstrate that improved calibration does not necessarily translate into lower decision costs or increased default detection under a fixed review budget. Ranking quality and probability calibration provide complementary, rather than interchangeable, information about model utility.

\subsection{Limitations and Subgroup Interpretation}
Although the test observations were excluded from model training and decision-threshold selection, analysts had previously examined their results. Accordingly, the present evaluation should be interpreted as a retrospective extension involving a previously inspected evaluation cohort, rather than as a fully independent confirmatory experiment. The class-stratified bootstrap analysis conditions on the observed bad-credit prevalence of approximately 30\% and retains the original model specifications. Changes in the underlying prevalence could alter review-queue composition, precision, and estimated decision costs. Furthermore, the training bootstrap resamples the development observations while keeping the test observations fixed. Neither procedure captures potential distributional changes arising from substantial shifts in lending practices over the intervening decades.

The repeated nested validation analysis considered four configurations spanning two model families. However, the resulting fold-level estimates are not statistically independent because the training partitions overlap and individual observations recur across validation repetitions. Therefore, these results characterize variability in model and threshold selection within the evaluated search space rather than providing independent replications of model performance. Additional uncertainty arises from the broader twelve-pipeline experimental search and the possibility of temporal and institutional changes in credit-risk patterns.

\subsection{Generalizability and Deployment Considerations}
The German credit records contain information about applicants who were granted credit. Consequently, the repayment behavior of rejected applicants is unobserved, preventing a direct assessment of model performance across the complete applicant population. In the Australian and Japanese datasets, historical approval decisions may also reflect institutional practices and selection mechanisms embedded in the original data. Additional limitations arise from the very small Japanese test review queue, which contains only five cases, and from the Australian dataset release, in which imputation was performed before the train--test partitioning. Moreover, synthetic interpolation applied to one-hot encoded features can generate fractional indicator values or combinations of attributes that do not correspond to valid applicant profiles. These characteristics should be considered when interpreting the cross-dataset findings and assessing their applicability to contemporary lending environments.

The subgroup analyses describe referral patterns under a common review budget rather than establishing comprehensive evidence of algorithmic fairness. Variables such as employment status, occupation, and credit limit may contain information correlated with characteristics that are excluded from explicit consideration. Furthermore, the relatively small German foreign-worker subgroup, the combined sex and personal-status variable, and the anonymized Australian attributes restrict the interpretability and statistical reliability of subgroup comparisons. Although the observed differences identify areas requiring further investigation, they do not independently establish the presence or absence of discriminatory model behavior. More comprehensive fairness assessments would require larger and more representative subgroup samples, richer attribute information, and additional analyses of potential proxy relationships.

Finally, the Taiwan results demonstrate that the relative performance of competing models can depend on the available review capacity. At a 20\% review budget, the random forest and logistic regression models shared 1,057 of their 1,200 selected applicants, while each model identified 143 applicants not selected by the other. These model-specific referrals accounted for the entire difference in the number of defaults identified under the two review policies. Following the applicants selected exclusively by each model would help determine differences in subsequent default outcomes, but observing defaults alone would not establish whether additional losses were prevented through the review process. A prospective comparison would need to record the actions taken after review and compare realized losses and review costs under the two policies at the same capacity.

\section{Conclusion}\label{sec:conclusion}
This study examined whether Random Forest (RF) provides a meaningful screening advantage over Logistic Regression (LR) when both models are constrained to refer the same number of applications. In the primary South German Credit test cohort, each model selected 40 of 200 applications. RF captured 28 of the 60 historically bad-credit cases, compared with 27 for LR. The one-case difference was small relative to its paired bootstrap uncertainty interval, $[-4,+5]$, and the exact paired comparison did not establish a statistically significant advantage. Across the five review capacities, the direction and magnitude of the difference varied, and the Holm-adjusted tests did not establish superiority for either model.

The supplementary cohorts reinforce the need for context-specific interpretation. RF captured 27 more next-month defaults than LR in the Taiwanese test cohort at a 1,200-case quota, but the cohort-level McNemar result was adjusted after Holm correction.  Explicitly, RF captured 27 additional defaults at 1,200 reviews. The paired McNemar p-value was 0.0132 and rose to 0.0529 after Holm adjustment across the four cohorts, above the 0.05 threshold. RF had a small point-estimate advantage in Australia, whereas LR captured more positive cases in the very small Japanese test cohort. These results do not support a general claim that RF is superior. Instead, they show that comparative screening yield can depend on the cohort, event definition, and review budget. Because the Australian and Japanese targets are historical approval decisions and the Taiwan target is a subsequent payment default, the four datasets should not be treated as repeated measurements of one common prediction task. 

The calibration and cost-threshold analyses also demonstrate that a probability-based decision rule is not equivalent to an exact-capacity ranking policy. A calibration map can change the number of referrals generated by a numerical threshold even when the ordering is largely preserved. Conversely, a fixed top-$K$ policy fixes workload but does not establish that the underlying probabilities are calibrated or that the resulting review decisions will produce financial benefit. The assumed 5:1 error-cost ratio is illustrative and does not represent observed monetary losses.

Several limitations constrain the conclusions. The German cohort is historically dated, has an enriched bad-credit fraction, and its held-out outcomes had been examined in earlier analyses; it is therefore not a fully independent confirmatory test. The Australian release had already undergone documented mean/mode replacement before distribution, but the original missing-cell mask is unavailable, so this preprocessing cannot be reconstructed within training folds. In the Japanese source, the tenure fact is absent for one development subject and is imputed using training-partition medians. The Japanese test cohort and its five-case review queue are extremely small. The four cohorts also have different target definitions. Although the estimator settings, software environments, input provenance, and reproducibility package are now documented, the December computational rerun constitutes verification by the study team, not third-party replication. The November exploratory analyses remain archived outputs; they were not re-executed as part of the December verification.

Future work should use a temporally separated, institutionally independent cohort with a prespecified review budget and a minimum practically meaningful improvement. It should record which referred cases receive additional assessment and whether those interventions change lending decisions, recoveries, realized losses, and processing costs. Such prospective evidence is necessary to determine whether a higher retrospective event-capture rate translates into measurable operational or economic benefit. Until then, the principal conclusion is methodological: credit-risk models intended for constrained screening should be compared at equal review capacity, with uncertainty and cohort-specific outcome definitions reported alongside conventional predictive metrics.

\section*{Supporting Information}
The December study-team computational verification used the four archived dataset input files and was checked against the manuscript tables. All 61 rows in Tables 1–10 agreed with the verification outputs at the reported precision. Separate verification code also checked the German 28-versus-27 comparison, the 10,000-draw paired bootstrap interval, the exact tests, calibration calculations, nested-validation results, and the other analyses described above. These checks establish computational consistency within the study team; they do not constitute third-party replication, remove the retrospective status of the previously examined German test cohort, or convert archived historical experiments into newly rerun experiments. The November exploratory analyses---the twelve-pipeline search, feature-selection and imputation studies, and leave-one-out run---remain archived outputs and were not rerun in December.

The December verification rerun used split and five-fold development seed 42; calibration inner seeds 170--174; nested outer seeds 199, 299, and 399; and target-encoding seed 42. The German paired bootstrap used 10,000 draws with seed 12112026, the other cohort bootstraps used 2,000 draws each with seed 6021, and training refits used seed 300. Historical interval calculations used seeds 900 and 1100 for the archived analyses. These seed and environment records are included in the package diagnostics. The public reproducibility package contains the original analysis code, notebook, inputs and historical outputs in its review directory, and the December verification outputs, input hashes, runtime information, split and fold maps, paired predictions, resampling results, table-cell audit, statistical-test outputs, and figures in its verified and overleaf directories. The GitHub repository provides clean rerun instructions. The exact v0.1.0 release is archived on Zenodo. The repository and archive document which analyses were rerun and which remain based on original archived outputs. The repository is available at \url{https://github.com/ranjan-py/credit-risk-review-capacity}, and the version 0.1.0 release is archived at \url{https://doi.org/10.5281/zenodo.25542197}.

\bibliographystyle{unsrtnat}
\bibliography{library}

\end{document}